\documentclass[preprint,12pt,authoryear]{elsarticle}
\usepackage[T1]{fontenc}
\usepackage[utf8]{inputenc}
\usepackage{lmodern}
\usepackage{amsmath,amssymb,amsthm}
\usepackage{booktabs,tabularx,longtable,array}
\usepackage{graphicx}
\usepackage{xcolor}
\usepackage{listings}
\usepackage{tikz}
\usetikzlibrary{arrows.meta,positioning,fit,calc}
\usepackage{microtype}
\usepackage{float}
\usepackage{xspace}
\usepackage{hyperref}
\hypersetup{colorlinks=true,linkcolor=blue!45!black,citecolor=blue!45!black,urlcolor=blue!45!black}
\usepackage[letterpaper,top=2cm,bottom=2cm,left=2cm,right=2cm,marginparwidth=1.75cm]{geometry}
\newtheorem{proposition}{Proposition}

\newcolumntype{Y}{>{\raggedright\arraybackslash}X}

\newcommand{\twoline}[2]{\begin{tabular}[t]{@{}c@{}}#1\\[-1pt]{\scriptsize #2}\end{tabular}}
\lstdefinestyle{dsl}{
 basicstyle=\ttfamily\footnotesize,
 breaklines=true,breakatwhitespace=false,
 columns=fullflexible,keepspaces=true,
 showstringspaces=false,frame=single,
 rulecolor=\color{black!25},backgroundcolor=\color{black!2},
 xleftmargin=0.2em,xrightmargin=0.2em,
 aboveskip=0.8em,belowskip=0.8em
}
\journal{Transportation Research Part C}

\begin{document}
\begin{frontmatter}
\title{A Utility-Grounded Language Model for Mode Choice Across Heterogeneous Travel Surveys}

\author[litrans]{Tareq Alsaleh}
\author[litrans]{Bilal Farooq \corref{cor1}}
\cortext[cor1]{Corresponding author (bilal.farooq@torontomu.ca).}
\affiliation[litrans]{organization={Laboratory of Innovations in Transportation (LiTrans), Toronto Metropolitan University},
            city={Toronto},
            state={Ontario},
            country={Canada}}

\begin{abstract}
Travel surveys collected across geographical contexts and periods provide complementary evidence on travel behaviour. Differences in survey design, explanatory variables and available alternatives, however, limit the extent to which this evidence can be exploited jointly. This paper develops a utility-grounded language model (UtilityLM) for mode choice that learns from heterogeneous travel surveys within a single architecture while retaining survey-specific variables and explicitly accommodating missing information. A domain-specific survey language represents traveller characteristics, trip conditions and transport alternatives through a common vocabulary and grammar. The model combines two complementary learning heads through a shared decoder: an autoregressive language-modelling head that predicts successive tokens and a utility head grounded in random utility maximization theory that ensures behavioural consistency in responses to service attributes. The framework is evaluated using Swissmetro, London Passenger Mode Choice and Canadian Bridging Divides surveys, spanning nearly three decades and incorporating both stated and revealed preferences. Despite representing these distinct settings within a single model, UtilityLM achieves predictive performance competitive with leading survey-specific models on Swissmetro and London, reducing test cross-entropy relative to linear multinomial logit by 9.5\% and 6.5\%, respectively. Joint estimation further improves prediction on London relative to the same architecture estimated on London observations alone. The utility formulation supports the estimation of marginal utilities, elasticities and component-specific values of time, with a smooth extension providing continuous marginal responses. The findings establish the potential for cumulative learning across heterogeneous travel surveys while preserving the behavioural structure required for transport policy and scenario analysis.
\end{abstract}
\begin{keyword}
\interlinepenalty=10000
Travel mode choice \sep Domain-specific language \sep Language model \sep Random utility \sep Behavioural consistency \sep Value of time \sep Joint estimation
\end{keyword}
\end{frontmatter}

\section{Introduction}\label{sec:intro}
Travel surveys document mobility under different transport systems, social conditions and periods of development. Household diaries, stated-preference experiments and smartphone panels each capture aspects of travel behaviour that may be absent from other sources \citep{axhausen2002observing}. Bringing these observations into a common modelling framework offers an opportunity to learn from their complementary information and to support choice prediction across several settings. However, surveys differ in their explanatory variables, alternative definitions, measurement conventions and information coverage. Joint modelling must accommodate this heterogeneity while preserving the behavioural interpretation needed to assess changes in transport services.

This problem links two longstanding objectives of travel demand analysis: predicting observed choices and understanding travellers' responses to time and monetary cost \citep{axhausen2008income,abrantes2011meta,small2012}. Random utility models provide a formal connection between service attributes, preferences and choice probabilities \citep{mcfadden1974,train2009}. Their usefulness for transport analysis depends on both the flexibility of the utility specification and the plausibility of its implied responses. Machine-learning methods offer substantial flexibility in representing observed heterogeneity, but predictive performance alone provides limited guidance about the direction and magnitude of those responses \citep{hillel2021review,wang2020dnn,vancranenburgh2022}. Recent learning-augmented choice models address this challenge by combining representation learning with explicit utility functions, heterogeneous taste parameters or behavioural constraints \citep{sifringer2020,han2022,wong2021,arkoudi2023combining,salvade2025}.

A further challenge arises when these models are used across heterogeneous surveys. Joint estimation has a well-established methodological basis, including the treatment of differences in utility scale between data sources \citep{swait1993scale}. Nevertheless, sharing information across surveys requires decisions about how variables are represented and which parts of the model are shared. Restricting a joint specification to variables observed in every survey can discard informative characteristics, whereas independent estimation leaves the representation of recurring traveller and trip attributes entirely separate. A common survey language offers a way to retain both shared and survey-specific fields: each observation describes the information available for that traveller and choice occasion, with absent values represented explicitly.

Recent research provides complementary foundations for this integration. Learning-augmented choice models connect flexible representations to explicit utility functions, while attention-based models learn contextual utilities over alternative sets \citep{wang2026tcnet}. Language-based travel models encode observations as text for prediction and adaptation across choice settings \citep{yang2024masked,mo2026,alsaleh2025,nishida2025,xu2027rag}, and language-guided symbolic methods assist utility discovery \citep{zhao2025athena}. Building on these developments, the present study connects a common survey-language representation to joint language and utility learning across heterogeneous data sources.

This paper develops a utility-grounded language model (UtilityLM), a decoder-only model trained from scratch on survey records written in a domain-specific survey language (DSL). Its architecture couples two learning heads through a shared decoder: a conventional autoregressive head predicts the next token in the survey record, while a utility head grounded in random utility maximization (RUM) theory estimates choice probabilities and enforces behavioural consistency in service-attribute responses. Joint estimation connects the learning of traveller and trip representations to the utility-based account of choice. A domain-specific language is a small vocabulary and grammar designed for one kind of data. Here, each survey response is written as a sequence of named fields describing the traveller, the trip and each available mode, followed by the chosen mode (Figure~\ref{fig:dsl-swiss}). Variables shared across surveys use the same field names, variables collected by only one survey are kept, and fields a survey did not collect are marked as missing. Complementary information can therefore contribute even when the surveys do not share an identical questionnaire.

This architecture enables a single trained model to serve geographically and temporally distinct survey settings while preserving survey-specific units, service-component definitions and offsets. It offers a common interface for prediction and conditional scenario analysis across the represented settings. The same representation provides a basis for incorporating additional locations or survey waves through appropriate data mappings and estimation, while retaining variables that would be lost under harmonization restricted to a common questionnaire.

The contribution of this paper lies in integrating language-based survey representation and RUM-based utility learning within a single model for spatially and temporally heterogeneous choice data. The shared representation preserves survey-specific variables and accommodates partially observed inputs, while complementary language-modelling and utility heads support prediction and behavioural analysis. A smooth utility formulation further enables continuous marginal responses and monetary trade-offs. Evaluation across three distinct surveys demonstrates the framework’s predictive capabilities relative to specialized choice models, with within-architecture ablations assessing the contributions of language supervision and joint estimation. In this sense, the model is a first step towards a foundation model for travel behaviour that can be extended to further surveys through the same survey language. 

The empirical analysis combines Swissmetro stated-preference observations, London Passenger Mode Choice (LPMC) travel diaries and revealed-preference trips from the Canadian Bridging Divides (BD) smartphone panel \citep{bierlaire2001swissmetro,hillel2018modechoice,alsaleh2026mobility}. These datasets differ in geography, collection period, mode coverage and traveller information, providing a substantive test of the proposed integration. Despite representing these heterogeneous settings within one model, the framework achieves predictive performance competitive with leading models estimated separately for Swissmetro and LPMC. The ablations identify gains from language supervision and joint estimation, while the behavioural analysis examines the utility functions, elasticities and monetary trade-offs implied by the fitted models.  To the best of our knowledge, this is the first time a domain-specific language model has been developed from the ground up for the mode choice prediction problem. Furthermore, by integrating the utility head, the model complies with the theories as well as maintains interpretability.

The remainder of the paper reviews the relevant literature in Section~\ref{sec:related}, develops the framework in Section~\ref{sec:method}, and describes the data and evaluation design in Section~\ref{sec:design}. Section~\ref{sec:results} presents the predictive and behavioural results, followed by their implications and the conclusions in Sections~\ref{sec:discussion} and~\ref{sec:conclusion}.

\section{Related work}\label{sec:related}
\subsection{Learning representations within choice models}
Representation learning has expanded the ways in which observed characteristics enter discrete choice models \citep{sifringer2023images}. L-MNL combines an explicitly specified utility component with a learned nonlinear component, separating their inputs to preserve the interpretation of selected direct effects \citep{sifringer2020}. TasteNet-MNL learns taste coefficients as functions of individual characteristics and incorporates behavioural knowledge through parameter transformations \citep{han2022}. Functional effects models extend this principle to individual-specific intercepts and slopes in panel data \citep{salvade2025functional}. These approaches establish a foundation for learning preference heterogeneity within an explicit utility specification.

Other formulations develop the flexibility of utility responses and interactions. ResLogit uses residual neural transformations to represent nonlinear cross-alternative effects \citep{wong2021}. RUMBoost learns utility contributions with gradient-boosted trees and provides a monotone smoothing construction for derivative-based behavioural analysis \citep{salvade2025}. Together, these studies show how learned representations and flexible utility functions can support both prediction and the analysis of marginal responses.

Transformer Choice Net (TCNet) applies attention-based learning to structured tabular choice data, with alternatives represented by numerical and categorical feature vectors or item-identity embeddings \citep{wang2026tcnet}. Its encoders capture interactions among alternatives, and a utility decoder converts these representations into choice probabilities. TCNet therefore uses a transformer architecture without a language-based input representation or a next-token learning objective. Its flexibility concerns the number and composition of available alternatives, while the feature encoding remains consistent within a fitted model. The present framework instead expresses survey observations in a common tokenized language and jointly trains complementary language-modelling and RUM-based utility heads. This representation accommodates shared variables, survey-specific fields and explicitly missing information, allowing spatially and temporally heterogeneous surveys to contribute to one jointly estimated model without reducing their inputs to the variables observed in every survey.

\subsection{Language representations of travel decisions}
Language-based approaches represent travel observations as sequences whose content can vary with the available information. \citet{yang2024masked} encode trip information as sentences and use masked-language-model representations in supervised mode-choice prediction. \citet{mo2026} study zero-shot prompting and language-model embeddings coupled with supervised predictors. LiTransMC adapts locally deployable causal language models through parameter-efficient fine-tuning \citep{alsaleh2025,alsaleh2025generative}. These studies establish textual representation and language-model adaptation as practical approaches to travel prediction.

The flexibility of language also permits alternatives to be described without fixing the output to a single survey's mode labels. \citet{nishida2025} evaluate sentence-based BERT models and prompted language models across different alternative sets, including prediction on datasets other than the one used for fine-tuning. ATHENA connects language and utility through a different mechanism: language-model-assisted discovery of group-level symbolic utility functions, followed by individual semantic adaptation \citep{zhao2025athena}. These contributions motivate a closer connection between flexible survey representations and explicit models of choice.

\subsection{Joint survey learning and the present contribution}
Pooling choice data from several sources has long been used to improve statistical efficiency, to combine the realism of revealed preferences with the experimental control of stated preferences, and to test whether preferences are stable across contexts \citep{benakiva1990switching,swait1993scale}. Joint estimation requires attention to differences in preferences and unobserved utility scale across sources \citep{swait1993scale}. For surveys with different questionnaires and choice sets, it also requires a representation that can preserve their complementary information. This paper addresses that representational problem alongside the utility formulation.

The proposed framework brings these developments together through a domain-specific survey language and a shared decoder with complementary language-modelling and RUM-based utility heads. In this respect, the model moves towards a foundation model for travel behaviour \citep{bommasani2021opportunities}: one model that learns from many surveys and can be extended to new ones.

\section{Methodology}\label{sec:method}

\begin{figure}[!h]
\centering
\includegraphics[width=\linewidth]{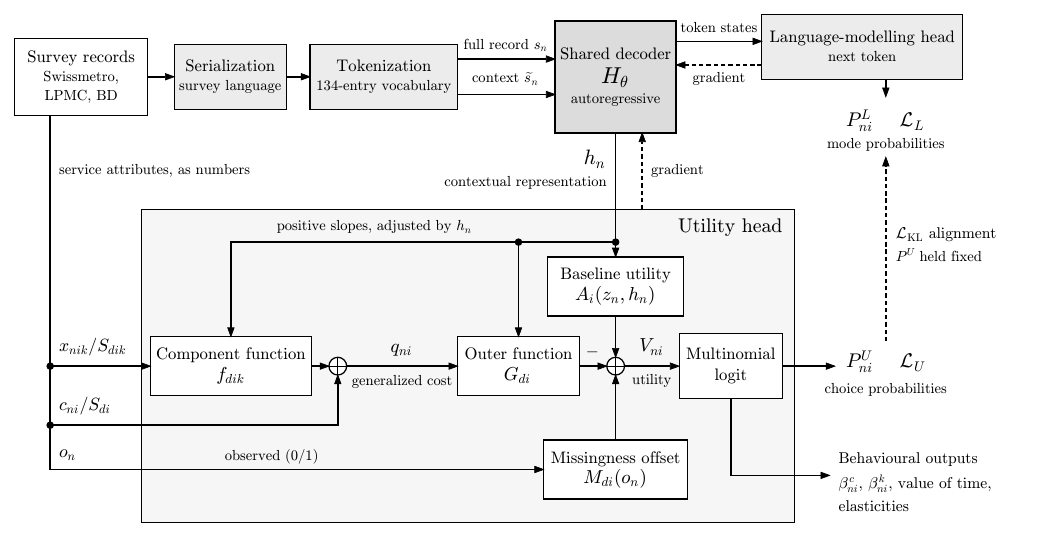}
\caption{Architecture of the utility-grounded language model (UtilityLM). One shared decoder $H_\theta$ reads each survey record in two forms: the full record $s_n$ for the language-modelling head, and the context $\widetilde s_n$, without service attributes, for the utility head. The utility head receives the service attributes directly as numbers and gives choice probabilities through a multinomial logit (Equation~\eqref{eq:constrained-utility}). Dashed arrows show gradients: both heads update the shared decoder (Equation~\eqref{eq:training-objective}).}
\label{fig:architecture}
\end{figure}

The proposed framework, UtilityLM, estimates a common mode choice model from surveys with different explanatory variables, alternative sets and service definitions. The survey language could describe other travel decisions, but the utility specification developed here is for mode choice. Survey observations are expressed through a shared language representation, which allows information collected in different settings to contribute to the same model while preserving survey-specific fields. This representation supports two complementary learning heads: a language-modelling head that predicts successive tokens in the survey record, and a utility head that relates traveller characteristics and transport service attributes to choice probabilities. Both heads are estimated jointly through a shared decoder, while the numerical utility specification retains the units and service components appropriate to each survey. Figure~\ref{fig:architecture} presents the architecture.

\subsection{Representation of survey observations}\label{sec:dsl}\label{sec:method-decoder}

Joint estimation requires observations from different surveys to share one representation. This subsection defines that representation and the two views of it used by the language-modelling and utility heads. Let observation $n$ belong to survey $d_n$, with observed choice $y_n$, available alternatives $\mathcal A_n$, traveller and trip characteristics $z_n$, and alternative-specific service attributes $x_{ni}$. Monetary cost is denoted by $c_{ni}$, while the nonmonetary attributes may include in-vehicle time, access and waiting time, transfers and congestion. Time components are measured in minutes, and monetary costs retain the currency of the corresponding survey.

Each observation is encoded as a structured sequence of named fields describing the traveller, trip, alternatives and observed choice. Field names identify the variables, and alternative-specific blocks associate service attributes with the relevant modes. This common survey language retains variables observed in only some datasets, using an explicit missing-value marker when a field is unavailable. A characteristic collected in one survey can therefore contribute to estimation even when it is absent from the others. Alternative availability is represented separately, so an unavailable mode is distinguished from an available mode with an unobserved attribute. The grammar and an abbreviated Swissmetro observation are shown in Figures~\ref{fig:dsl-grammar} and~\ref{fig:dsl-swiss}; complete records are provided in~\ref{app:dsl}.

\begin{figure}[!ht]
\begin{lstlisting}
<profile fields> | <trip fields> | <alternative blocks>
  -> {"choice": "<chosen mode>"}

<field>       := <key>=<value>
<value>       := <numeric value> | <category> | na
<alternative> := <mode>: <attribute fields> a=<0 or 1>
\end{lstlisting}
\caption{Structure of the travel DSL. Angle-bracket expressions identify grammar components rather than literal tokens.}
\label{fig:dsl-grammar}
\end{figure}

\begin{figure}[!ht]
\begin{lstlisting}
age=3 gen=1 inc=2 ... first_class=0 ticket_type=1 ...
| d=na purp=work ...
| car: t=117 c=65 a=1
  train: t=112 c=48 a=1 wait=60 he=120
  sm: t=63 c=52 a=1 wait=10 he=20
-> {"choice": "sm"}
\end{lstlisting}
\caption{Abbreviated Swissmetro observation. Time and waiting are measured in minutes and cost in CHF. Here, \texttt{sm} refers to the Swissmetro (SM) alternative.}
\label{fig:dsl-swiss}
\end{figure}

The two learning heads use different views of this record. The language-modelling head receives the complete sequence, including alternative attributes, and learns to predict the observed choice from the preceding information. The utility head uses a filtered sequence containing traveller and trip characteristics, with service attributes supplied separately in numerical form. Its contextual representation is
\begin{equation}
 h_n=H_\theta(\widetilde s_n)_{\rightarrow}.
 \label{eq:context-representation}
\end{equation}
where $H_\theta$ denotes the shared decoder, $\widetilde s_n$ is the filtered sequence, and the subscript $\rightarrow$ selects the decoder state at the arrow token that ends $\widetilde s_n$ and precedes the choice. The decoder is trained from scratch on the survey corpus, with both learning objectives contributing to the estimation of $\theta$.

The filtered sequence excludes alternative-specific service attributes, availability fields and explicit survey identifiers. Consequently, a change in an alternative's travel time or cost does not alter $h_n$ when traveller and trip characteristics are held fixed. This separation allows context to explain preference heterogeneity while preserving an explicit relationship between service attributes and utility. Survey-specific numerical settings enter the utility calculation directly, rather than through a separate survey embedding. Detailed encoding and architectural settings are retained in~\ref{app:representation-details}.

\subsection{Utility specification and choice probabilities}\label{sec:method-utility}

Choice behaviour is represented within the random utility maximization framework \citep{ben1985discrete}. Individual $n$ selects the available alternative with the highest utility, $U_{ni}=V_{ni}+\varepsilon_{ni}$, where $V_{ni}$ is systematic utility and $\varepsilon_{ni}$ represents unobserved influences. Assuming independent and identically distributed type-I extreme-value errors gives the multinomial logit probability:
\begin{equation}
 P^U_{ni}=\frac{\mathbf 1\{i\in\mathcal A_n\}\exp(V_{ni})}
 {\sum_{j\in\mathcal A_n}\exp(V_{nj})}.
 \label{eq:utility-probabilities}
\end{equation}
Observed preference heterogeneity enters through traveller and trip characteristics and their learned representation. Conditional on these inputs, the probability specification retains the Independence of Irrelevant Alternatives (IIA) property of multinomial logit.

Systematic utility combines baseline preferences with the disutility of a normalized generalized-cost index, $q_{ni}$. The index combines monetary cost and component-specific service burdens, allowing their contributions to vary nonlinearly with attribute levels and traveller context:
\begin{align}
 q_{ni}
 &=o_{ni0}\frac{c_{ni}}{S_{di}}
   +\sum_k o_{nik} f_{dik}\!\left(\frac{x_{nik}}{S_{dik}};h_n\right),
 \label{eq:generalized-cost}\\
 V_{ni}
 &=A_i(z_n,h_n)+M_{di}(o_n)-G_{di}(q_{ni};h_n),
 \label{eq:constrained-utility}\\
 M_{di}(o_n)
 &=(1-o_{ni0})m_{di0}+\sum_k(1-o_{nik})m_{dik}.
 \label{eq:missing-offset}
\end{align}
Here, $d=d_n$ denotes the survey containing observation $n$, and the subscripts $d$, $i$ and $k$ index the survey, alternative and service component; for example, $S_{dik}$ and $f_{dik}$ apply to component $k$ of alternative $i$ in survey $d$. Further, $x_{nik}$ is nonmonetary service component $k$ of alternative $i$, $S_{di}>0$ and $S_{dik}>0$ are numerical scaling factors, and $o_{ni0} \in \{0,1\}$ and $o_{nik} \in \{0,1\}$ indicate whether cost and service component $k$ are observed, with $o_n$ collecting these indicators. The parameters $m_{di0}$ and $m_{dik}$ are learned utility offsets applied when the cost or component $k$ is missing. The functions $f_{dik}$ convert nonmonetary attributes into normalized generalized-cost contributions, while $G_{di}$ represents the disutility associated with their combined burden. Both are increasing functions with value zero at the origin.

This construction accommodates nonlinear responses at two levels. Component functions represent changes in sensitivity to individual attributes, such as waiting or in-vehicle time, while the outer function represents changes in sensitivity to the total service burden. Monetary cost enters the index with coefficient $1/S_{di}$ and provides the reference for deriving monetary trade-offs. The scaling factors normalize the numerical inputs within each survey; they do not establish a common unobserved utility scale across populations.

Baseline utility accounts for differences in mode preferences associated with traveller and trip characteristics:
\begin{equation}
\begin{aligned}
 \widetilde A_{ni}
 &=a_i+w_i^\top h_n+\gamma_i(h_n)^\top\phi(z_n),\\
 A_i&=\widetilde A_{ni}-\widetilde A_{n,\mathrm{car}}.
\end{aligned}
 \label{eq:context-asc}
\end{equation}
Here, $a_i$ is an alternative-specific constant, $w_i$ is a learned weight vector applied to the context state, $\phi(z_n)$ contains scaled numerical characteristics, and $\gamma_i(h_n)$ allows their coefficients to depend on the learned context. Subtracting the car baseline establishes the common additive reference without removing the generalized-cost contribution of car. The coefficient transformations and numerical feature definitions are reported in~\ref{app:representation-details}.

Missing service attributes are excluded from the generalized-cost sum and represented through the learned offsets in Equation~\eqref{eq:missing-offset}. An observed zero therefore remains distinct from an unobserved value. Combined with the missing-field representation in the survey language, this treatment permits incomplete observations to enter joint estimation without external imputation of every absent variable. The offsets capture associations between missingness and choice rather than estimating the missing attribute values.

\subsection{Nonlinear and smooth utility functions}\label{sec:method-piecewise}

A utility that is linear in each attribute implies the same marginal sensitivity, and hence the same value of time, at every attribute level. This subsection relaxes that restriction while keeping $f_{dik}$ and $G_{di}$ increasing. It introduces a piecewise-linear formulation and a smooth formulation with continuous marginal responses. The component and outer functions are specified through positive slopes over four segments. For knots $0=\kappa_0<\kappa_1<\kappa_2<\kappa_3$, the piecewise-linear formulation is
\begin{equation}
 F(u;s,\kappa)
 =s_0u+\sum_{r=1}^{3}(s_r-s_{r-1})(u-\kappa_r)_+,
 \qquad s_r>0.
 \label{eq:integrated-slopes}
\end{equation}
where $(v)_+=\max(v,0)$. Separate functions are used for each relevant service component and for the outer generalized-cost transformation. Their slopes combine shared parameters, survey-specific offsets and adjustments derived from $h_n$, allowing travellers with different characteristics to have different marginal responses.

Positive slopes ensure increasing service burdens, while their relative magnitudes remain unrestricted. The functions can therefore represent either increasing or decreasing marginal sensitivity across successive attribute ranges. Knots and scaling factors are calculated from the training observations and remain fixed during estimation; their construction and the complete slope parameterization are provided in~\ref{app:representation-details}.

\label{sec:method-smooth}
The piecewise-linear formulation yields continuous utility functions, but their marginal responses change abruptly at the knots. For behavioural analysis, a smooth formulation replaces these step changes with linear interpolation between positive knot slopes:
\begin{align}
 s(u)&=s_0+\sum_{r=1}^{3}(s_r-s_{r-1})\,\phi_r(u),
 \label{eq:smooth-slope}\\
 \phi_r(u)&=\min\!\left\{1,\max\!\left\{0,\frac{u-\kappa_{r-1}}{\kappa_r-\kappa_{r-1}}\right\}\right\},
 \nonumber\\
 \widetilde F(u;s,\kappa)&=\int_0^u s(v)\,dv\nonumber\\
 &=s_0u+\sum_{r=1}^{3}(s_r-s_{r-1})\Bigl[(u-\kappa_{r-1})\phi_r(u)
   -\tfrac12(\kappa_r-\kappa_{r-1})\phi_r(u)^2\Bigr].
 \label{eq:smooth-integral}
\end{align}
Because interpolation occurs between positive values, the resulting function remains increasing and has a continuous first derivative. Applying this construction to both the component functions and the outer transformation provides continuous marginal utilities and monetary trade-offs while retaining the behavioural restrictions of the piecewise-linear specification. Both formulations use the same contextual representation, knots, scales and estimation objectives, but are fitted separately.

\subsection{Behavioural responses and monetary trade-offs}\label{sec:method-properties}

The utility specification provides analytical expressions for service-attribute responses when traveller and trip context, alternative availability and observation indicators are held fixed. The following proposition formalizes these properties for the numerical utility pathway.

\begin{proposition}[Conditional monotonicity and local substitution]
\label{prop:conditional-monotonicity}
Suppose that the survey, the retained traveller and trip context, the availability of alternatives and the observation indicators are held fixed. For an available alternative with observed attributes, increasing its cost or any included nonmonetary component cannot increase its utility or own-choice probability, and cannot decrease the probabilities of other available alternatives. Away from knots (everywhere for the smooth formulation), let $G'_{ni}$ and $f'_{nik}$ denote the applicable positive slopes. Then
\begin{equation}
\begin{aligned}
 \beta^c_{ni}:=\frac{\partial V_{ni}}{\partial c_{ni}}
 &=-\frac{G'_{ni}}{S_{di}},\\
 \beta^k_{ni}:=\frac{\partial V_{ni}}{\partial x_{nik}}
 &=-\frac{G'_{ni}f'_{nik}}{S_{dik}}.
\end{aligned}
 \label{eq:effective-betas}
\end{equation}
\begin{equation}
\begin{aligned}
 \frac{\partial P^U_{ni}}{\partial x_{nik}}
 &=P^U_{ni}(1-P^U_{ni})\beta^k_{ni},\\
 \frac{\partial P^U_{nj}}{\partial x_{nik}}
 &=-P^U_{nj}P^U_{ni}\beta^k_{ni},\quad j\ne i.
\end{aligned}
 \label{eq:probability-derivatives}
\end{equation}
The corresponding probability expressions also hold for monetary cost.
\end{proposition}
\begin{proof}
Input separation leaves the baseline utility, conditioning terms and missingness offsets unchanged under the specified attribute change. The positive slopes in Equations~\eqref{eq:component-slopes} and~\eqref{eq:outer-slopes} imply increasing component and outer functions. Applying the chain rule to Equations~\eqref{eq:generalized-cost} and~\eqref{eq:constrained-utility} gives the utility derivatives in Equation~\eqref{eq:effective-betas}; differentiating the masked softmax gives Equation~\eqref{eq:probability-derivatives}. Monotonicity of the integrated functions across knots extends the result to finite changes, including points at which the piecewise formulation has no ordinary derivative.
\end{proof}

For a time component expressed in minutes, the implied value of time is
\begin{equation}
 \operatorname{VoT}_{nik}
 =60\frac{\beta^k_{ni}}{\beta^c_{ni}}
 =60\frac{S_{di}}{S_{dik}}f'_{nik},
 \label{eq:component-vot}
\end{equation}
expressed in survey currency per hour. The outer slope cancels from this ratio, so the conditional value of time depends on the component function and traveller context, whereas the outer transformation determines marginal utility levels and probability responsiveness. Ratios involving transfer counts or congestion retain the corresponding non-time units. Direct and cross elasticities are calculated as $E_{j\leftarrow ik}=(x_{nik}/P^U_{nj})\,\partial P^U_{nj}/\partial x_{nik}$ wherever defined.

These measures connect the fitted model to transportation applications involving service changes and monetary trade-offs. Their interpretation remains conditional on the recorded context and the empirical support of the data: the architecture establishes response direction, while the estimated magnitudes depend on the specification and measurement quality. These properties apply to the utility head; the language-based choice output is estimated without the same monotonicity restrictions.

\subsection{Joint language and choice estimation}\label{sec:method-training}

Estimation combines the likelihood of observed choices with language supervision from the complete survey records. The utility head learns the relationship between numerical service attributes, traveller context and choice, while next-token prediction provides additional supervision from the structure and content of the survey sequences. A separate language-choice loss evaluates the probability assigned to the observed mode, and an alignment term encourages agreement between the language and utility choice distributions.

Let $P^L_{ni}$ denote the language head's choice probability after restricting its output to the mode tokens and masking unavailable alternatives. For a minibatch $B$ with survey weights $w_d$, let $\langle\ell_n\rangle_w=\sum_{n\in B}w_{d_n}\ell_n/\sum_{n\in B}w_{d_n}$ denote the weighted mean of a per-observation loss $\ell_n$. The joint objective is
\begin{align}
 \mathcal L
 &=\mathcal L_U+0.05\mathcal L_{\mathrm{tok}}
   +\mathcal L_{L}+0.05\mathcal L_{\mathrm{KL}}+\mathcal R,
 \label{eq:training-objective}\\
 \mathcal L_U&=\langle-\log P^U_{ny_n}\rangle_w,
 &\mathcal L_L&=\langle-\log P^L_{ny_n}\rangle_w,\\
 \mathcal L_{\mathrm{KL}}
 &=\left\langle D_{\mathrm{KL}}\!\left(
       \operatorname{stopgrad}(P^U_n)\,\Vert\,P^L_n\right)\right\rangle_w.
 \label{eq:kl-alignment}
\end{align}
The next-token loss $\mathcal L_{\mathrm{tok}}$ averages cross-entropy over non-padding tokens, including the supervised choice suffix. Causal attention \citep{vaswani2017attention} ensures that each prediction uses only the preceding sequence. The utility-choice and language-choice losses use survey weights, whereas the token average has no additional survey weight.

The alignment term encourages the language head to reproduce the utility-based choice distribution. The utility distribution is held fixed when differentiating this term, while both heads update the shared decoder through their respective objectives. Language supervision can consequently influence utility predictions through the learned contextual representation.

The regularizer $\mathcal R$ controls contextual and survey-specific deviations, differences between adjacent slopes and missingness offsets. Survey sampling and loss weighting determine the contribution of each dataset to estimation, with the numerical settings reported in~\ref{app:implementation-details}. Estimation duration is selected using development data before each formulation is initialized afresh and fitted to the complete training sample. 

\section{Data and experimental design}\label{sec:design}

\subsection{Survey data and sample partitions}\label{sec:datasets}

The empirical analysis combines the open-access Swissmetro and London Passenger Mode Choice (LPMC) data with the closed-access Bridging Divides (BD) observations, covering stated and revealed preferences across three geographical settings and collection periods. Each dataset is mapped to the common survey language while retaining its available alternatives, service components and monetary units. The resulting sample contains 72,686 training observations and 31,938 test observations, with partitions and information coverage summarized in Tables~\ref{tab:dataset_partitions} and~\ref{tab:survey_coverage}.

\paragraph{Swissmetro}
The Swissmetro stated-preference survey examines intercity choices among conventional rail, car and a proposed underground magnetic-levitation service in Switzerland \citep{bierlaire2001swissmetro}. Conducted in 1997--1998 through rail-user interviews and a road-user survey, it contains nine choice tasks per respondent \citep{swissmetroCodebook}. The modelling sample comprises 9,036 observations from 1,004 respondents, divided into 6,318 training observations from 702 respondents and 2,718 test observations from 302 respondents. Partitioning by respondent keeps each individual's repeated choices within one sample. Travel times are expressed in minutes and costs in CHF. Holders of the Swiss annual season ticket pay no additional fare for each trip, so their train and SM costs are set to zero before estimation \citep{bierlaire2001swissmetro}.

\paragraph{London Passenger Mode Choice}
LPMC combines London Travel Demand Survey diaries with reconstructed routes and level-of-service attributes for walking, cycling, public transport and driving \citep{hillel2018modechoice}. Its 81,086 trips were recorded between April 2012 and March 2015, permitting a chronological partition in which the first two survey years provide 54,766 training observations and the third year provides 26,320 test observations. The test sample contains 10,555 individuals in 5,891 households. Public transport is retained as a single choice alternative, while its observed time components enter the numerical utility separately. Times and costs are expressed in minutes and GBP, respectively.

\paragraph{Bridging Divides}
The BD observations originate from the BDMobility smartphone study in the Greater Toronto Area and Greater Montr\'{e}al \citep{alsaleh2026mobility}. The application records travel semi-passively and allows participants to review inferred modes and trip purposes \citep{alsaleh2026perceptions,otchere2026smartphone}. The present analysis uses revealed-preference trips from 100 participants with at least 14 active recording days between October 2024 and November 2025; the study's stated-preference observations are excluded. With at least two weeks of recording per participant, the revealed-preference trips provide rich evidence on behavioural rhythms, habitual travel, spatial anchor points and rare travel events.

Trip processing and the construction of non-chosen alternatives follow \citet{alsaleh2026mobility}. Chosen-trip attributes are derived from processed GPS trajectories, whereas driving and transit alternatives are generated using a routing service. Car costs combine distance-based operating costs with applicable parking charges, and transit costs use agency fares. Removing 3,925 records with fewer than two available conventional alternatives from the 18,427 source trips gives 14,502 choice observations. The choice set comprises car, bus, subway, commuter rail, walking and cycling, with durations measured in minutes and costs in CAD.

A fixed respondent-disjoint partition allocates 11,602 observations from 80 participants to training and 2,900 observations from 20 participants to testing. The allocation balances observed sample characteristics without using model predictions. Because chosen and non-chosen travel times are obtained through different measurement processes, their implications for prediction and behavioural interpretation are examined in Section~\ref{sec:results-behaviour} and~\ref{app:bdlm}.

\begin{table}[tb]
  \centering
  \scriptsize
  \caption{Sample sizes by dataset and estimation partition.}
\label{tab:dataset_partitions}
  \begin{tabular}{lrrrr}
    \toprule
    Dataset & \shortstack{Development\\fitting} & \shortstack{Development\\validation} & \shortstack{Full training\\pool} & Holdout \\
    \midrule
    Swissmetro & 5,067 & 1,251 & 6,318 & 2,718 \\
    LPMC       & 43,810 & 10,956 & 54,766 & 26,320 \\
    BDMobility & 9,282 & 2,320 & 11,602 & 2,900 \\
    \midrule
    Total      & 58,159 & 14,527 & 72,686 & 31,938 \\
    \bottomrule
  \end{tabular}
\par\smallskip
\begin{minipage}{\linewidth}
\footnotesize
Note: Entries are choice observations. Development training and validation partition the full training sample. Final models are estimated on the full training sample after selection of the estimation duration.
\end{minipage}
\end{table}

\begin{table}[tb]
\centering
\scriptsize
\caption{Survey characteristics and information coverage.}
\label{tab:survey_coverage}
\begin{tabularx}{\textwidth}{@{}lYYY@{}}
\toprule
 & Swissmetro & LPMC & BDMobility \\
\midrule
Geography & Switzerland & London, UK & Toronto and Montr\'{e}al, Canada \\
Collection period & 1997--1998 & 2012--2015 & 2024--2025 \\
Choice evidence & Stated preference & Revealed preference & Revealed preference \\
Alternatives & 3 & 4 & 6 \\
Context fields & 12 & 12 & 45 \\
Distinctive context & Ticket type, payment responsibility, luggage, seating & Fuel and fare type, departure time, day of week & Household, built environment, integration, well-being, weather \\
Cost currency & CHF & GBP & CAD \\
\bottomrule
\end{tabularx}
\par\smallskip
\begin{minipage}{\linewidth}
\footnotesize
Note: Context-field counts include fields with at least one observed value in the modelling sample, including survey descriptors. They are not counts of independent predictors or fields observed for every record. Alternative-specific time, cost and availability inputs are additional.
\end{minipage}
\end{table}

The surveys provide complementary information as well as different choice settings. In particular, BD contains a broader set of household, environmental and personal characteristics than the two public datasets. These fields remain available to the shared representation even when absent from other surveys, allowing joint estimation to use their information without imposing an identical questionnaire across datasets.

\subsection{Estimation protocol and ablation experiments}

The reported models use the training and validation subdivisions in Table~\ref{tab:dataset_partitions}. Each formulation is estimated over an eight-epoch schedule, with validation utility cross-entropy used to select the estimation duration among epochs satisfying the numerical and behavioural criteria in~\ref{app:implementation-details}. The selected durations are seven epochs for the piecewise-linear formulation and five for the smooth formulation. Each model is then initialized afresh and estimated on the full training sample for the selected duration. Vocabulary construction, scaling factors and knots use only the training observations available at each stage. Table~\ref{tab:implementation} in~\ref{app:implementation-details} lists the architecture and optimization settings of both formulations. The architecture and optimization settings were established through iterative model development and manual hyperparameter refinement. Performance on the fixed holdout samples informed earlier stages of model development, while estimation duration for the reported specifications was selected using the validation partitions. Development and final estimation required approximately 3.3 hours for the piecewise-linear formulation and 4.7 hours for the smooth formulation, with each specification estimated on a single GPU.

Survey exposure is controlled through both sampling and loss weighting. Observations are sampled with replacement using survey selection probabilities proportional to $N_d^{0.6}$, where $N_d$ is the corresponding training sample size, a form of the temperature-based sampling used to balance languages in multilingual models \citep{arivazhagan2019massively}. The utility-choice and language-choice losses use survey weights $w_d$ of 2.0 for Swissmetro, 2.0 for LPMC and 0.3 for BD, placing greater emphasis on the two public benchmarks. The piecewise-linear and smooth formulations share the architecture, objectives, partitions and selection procedure but are estimated independently. Both are evaluated for predictive performance, while the smooth formulation provides the primary behavioural indicators.

Two ablation experiments examine the contribution of language supervision and joint survey estimation within the proposed architecture. The first jointly removes next-token prediction, language-based choice supervision and distributional alignment, retaining the utility-choice objective and the architecture used to construct the contextual representation. It therefore assesses the combined contribution of the language objectives rather than the effect of next-token prediction alone.

The second estimates the same architecture and vocabulary separately for each survey. These estimates retain the survey-exposure and learning-rate construction, with smaller batches and the associated loss normalization. Comparisons use development-selected durations, supplemented by predefined seven-epoch estimates to assess sensitivity to estimation duration.

\subsection{Benchmark models and comparison design}

Predictive benchmarks comprise TasteNet \citep{han2022}, ResLogit \citep{wong2021} and RUMBoost-PCUF \citep{salvade2025}. These are not conventional machine-learning classifiers but hybrid models that embed machine learning within random utility theory: TasteNet learns taste coefficients as functions of individual characteristics, ResLogit adds residual neural transformations to a multinomial logit, and RUMBoost-PCUF learns utility functions with gradient-boosted trees. Each therefore combines predictive flexibility with the behavioural interpretability of a utility specification, which makes them demanding benchmarks. Each is estimated separately for the corresponding survey and evaluated on the same test observations as the proposed model. RUMBoost-PCUF also provides a behavioural comparison because its smooth monotone utility functions permit the calculation of marginal utilities and monetary trade-offs \citep{salvade2025}. The separate-survey ablation complements these literature benchmarks by examining joint estimation within the same model architecture.

A linear multinomial logit reference model is estimated using the numerical inputs supplied to the proposed utility head. Its specification includes alternative-specific constants and time-component coefficients, a generic cost coefficient, and alternative-specific coefficients for 25 traveller and trip characteristics, with car as the reference alternative. Missing numerical attributes are entered as zero with an accompanying indicator, and alternative availability is enforced in the likelihood.

The comparisons concern the performance of the fitted specifications on common test samples. Models differ in feature specification, regularization and tuning procedures, while the shared framework also uses training observations from the other surveys. For BD, the benchmark specification with lower test cross-entropy was retained from two available selection protocols. This test-dependent choice favours the benchmarks and is documented in~\ref{app:protocols}.

\subsection{Predictive and behavioural evaluation}

Predictive performance is assessed primarily through test cross-entropy loss,
\begin{equation}
\operatorname{CEL}
=
-\frac{1}{N}\sum_{n=1}^{N}\log P_n(y_n),
\label{eq:eval-cel}
\end{equation}
calculated separately for each survey without the weights used during estimation. Accuracy, the multiclass Brier score \citep{glenn1950verification} and expected calibration error (ECE) \citep{guo2017calibration} provide complementary assessments of classification and probability quality. ECE uses 15 equal-width confidence bins, with reliability plots used to examine calibration across the prediction range. Differences between observed mode shares and mean predicted probabilities assess aggregate agreement.

Behavioural evaluation examines marginal utilities, choice-probability elasticities and monetary rates of substitution on eligible test observations. Derivatives are calculated in the original attribute units, conditional on traveller and trip context, availability and observation indicators. Cost-derivative summaries include observed zero costs, whereas reported value-of-time distributions require positive observed monetary cost and positive component time.~\ref{app:distributions} provides the complete eligibility definitions and distributions.

Finite-change scenarios extend this analysis beyond local derivatives. For public transport, proportional-time scenarios vary all observed time components measured in minutes by the same proportion, while component-specific values of time concern changes in one component at a time. Analytical derivatives are checked against automatic differentiation, and numerical checks assess the direction of finite responses and agreement between derivative ratios and reported monetary trade-offs.

The comparison of piecewise-linear and smooth formulations also considers how estimated values of time vary around the function knots. The maximum near-knot median ratio compares observations within 15\% above and below each knot, retaining the largest ratio in either direction. The segment $R^2$ measures the proportion of variance in $\log_{10}$ value of time explained by knot-segment membership. Because these summaries compare different observations, they reflect differences in traveller context as well as attribute levels and are interpreted as descriptive distributional measures.

\subsection{Uncertainty and repeated observations}

Uncertainty is assessed using 2,000 paired cluster-bootstrap samples, resampling complete respondents for Swissmetro and BD and complete households for LPMC. Using the same resampled clusters across models preserves the pairing of their predictions while accounting for dependence among repeated observations. Additional sensitivity estimates assign equal weight to each respondent or household, complementing the primary results calculated per observation.

The resulting nominal 95\% intervals are conditional on the fitted models, exclude variation from training initialization and model selection, and are not adjusted for multiple comparisons. Precision is particularly limited for sparsely represented BD alternatives because the test sample contains only 20 respondents. Although final estimation durations are selected using development data, the test sets were inspected during earlier architecture development; the reported comparisons therefore constitute a retrospective evaluation rather than an independent confirmatory assessment.

\section{Results}\label{sec:results}

\subsection{Predictive performance}\label{sec:results-prediction}
Despite representing three heterogeneous travel surveys within a single model, UtilityLM achieves predictive performance competitive with leading choice models estimated separately for Swissmetro and LPMC. The piecewise-linear utility formulation records test cross-entropy losses of 0.6879 and 0.6672, respectively, yielding lower point estimates than all four external benchmarks on both surveys (Table~\ref{tab:cel}). The paired comparisons indicate improvements over ResLogit and linear MNL on both surveys and over TasteNet on LPMC. Differences relative to the strongest benchmark, RUMBoost-PCUF, are small, with confidence intervals encompassing zero (Table~\ref{tab:contrasts}).

For BD, the shared utility model improves on TasteNet and performs similarly to linear MNL, while RUMBoost-PCUF provides the strongest prediction. Its cross-entropy is 0.3766, compared with 0.4993 for the proposed piecewise-linear formulation. RUMBoost-PCUF is estimated on BD alone, whereas the shared model represents all three surveys. Estimating the proposed architecture on BD alone gives a similar loss of 0.4899 (Table~\ref{tab:controls}), so the difference is not mainly a cost of joint estimation. The results therefore demonstrate competitive prediction from the shared model on the two public benchmarks, with performance varying across survey settings. The unusually low loss of the BD language head is affected by numerical recording precision and is qualified in~\ref{app:bdlm}; the principal benchmark comparisons use the utility head.

\begin{table}[tbp]
\centering
\scriptsize
\setlength{\tabcolsep}{3pt}
\caption{Utility-head cross-entropy (CEL) on all 31,938 holdout observations, with nominal 95\% paired cluster-bootstrap intervals (respondents for Swissmetro and BD, households for LPMC; 2,000 draws). Literature methods are per-dataset refits on the same rows. Lower values are better. Each cell gives the CEL and, below it, the interval.}
\label{tab:cel}
\begin{tabular}{lccc}
\toprule
Model & Swissmetro & LPMC & BD \\
\midrule
\multicolumn{4}{l}{\emph{Utility models}}\\
UtilityLM (piecewise) utility head & \twoline{0.6879}{[0.6249, 0.7591]} & \twoline{0.6672}{[0.6494, 0.6864]} & \twoline{0.4993}{[0.3369, 0.6847]} \\
RUMBoost-PCUF & \twoline{0.6974}{[0.6402, 0.7577]} & \twoline{0.6715}{[0.6540, 0.6896]} & \twoline{0.3766}{[0.2893, 0.4556]} \\
TasteNet & \twoline{0.7051}{[0.6491, 0.7724]} & \twoline{0.6852}{[0.6679, 0.7036]} & \twoline{0.6368}{[0.5315, 0.7565]} \\
ResLogit & \twoline{0.7127}{[0.6436, 0.8009]} & \twoline{0.6850}{[0.6679, 0.7030]} & \twoline{0.5937}{[0.4608, 0.7477]} \\
Linear MNL (reference)\textsuperscript{a} & \twoline{0.7599}{[0.6928, 0.8415]} & \twoline{0.7136}{[0.6954, 0.7325]} & \twoline{0.4974}{[0.3674, 0.6334]} \\
\midrule
\multicolumn{4}{l}{\emph{Smooth version (behavioural analysis)}}\\
UtilityLM (smooth) utility head & \twoline{0.6872}{[0.6278, 0.7560]} & \twoline{0.6745}{[0.6563, 0.6937]} & \twoline{0.4715}{[0.3431, 0.6271]} \\
\midrule
\multicolumn{4}{l}{\emph{Language-model output}}\\
UtilityLM (piecewise) LM head & \twoline{0.7302}{[0.6800, 0.7827]} & \twoline{0.7030}{[0.6846, 0.7220]} & \twoline{0.2440}{[0.1868, 0.3069]}\textsuperscript{b} \\
\bottomrule
\end{tabular}
\par\smallskip\begin{minipage}{\linewidth}\footnotesize
\textsuperscript{a}Availability-aware linear MNL estimated on the same training rows and numeric inputs: alternative-specific constants, alternative-specific time components, a generic cost coefficient and alternative-specific coefficients for the 25 person and trip features of the utility head (car as reference).\\
\textsuperscript{b}Affected by a formatting cue in the BD inputs (\ref{app:bdlm}); not interpreted as predictive skill.
\end{minipage}
\end{table}

\begin{table}[tbp]
\centering
\scriptsize
\setlength{\tabcolsep}{3pt}
\caption{Paired utility-head CEL differences on the holdouts (first model minus second; negative values favour the first model). Bold intervals exclude zero. Intervals are nominal 95\% paired cluster-bootstrap intervals (below each difference); they reflect sampling of the holdout only, not training variation.}
\label{tab:contrasts}
\begin{tabular}{lccc}
\toprule
Difference & Swissmetro & LPMC & BD \\
\midrule
\multicolumn{4}{l}{\emph{UtilityLM (piecewise) minus}}\\
\quad RUMBoost-PCUF & \twoline{$-$0.0095}{[$-$0.0450, $+$0.0373]} & \twoline{$-$0.0044}{[$-$0.0095, $+$0.0005]} & \twoline{\textbf{$+$0.1227}}{\textbf{[$+$0.0261, $+$0.2436]}} \\
\quad TasteNet & \twoline{$-$0.0172}{[$-$0.0408, $+$0.0057]} & \twoline{\textbf{$-$0.0180}}{\textbf{[$-$0.0232, $-$0.0129]}} & \twoline{\textbf{$-$0.1376}}{\textbf{[$-$0.2584, $-$0.0080]}} \\
\quad ResLogit & \twoline{\textbf{$-$0.0248}}{\textbf{[$-$0.0529, $-$0.0008]}} & \twoline{\textbf{$-$0.0178}}{\textbf{[$-$0.0229, $-$0.0129]}} & \twoline{$-$0.0944}{[$-$0.1970, $+$0.0358]} \\
\quad Linear MNL (reference) & \twoline{\textbf{$-$0.0720}}{\textbf{[$-$0.1089, $-$0.0392]}} & \twoline{\textbf{$-$0.0464}}{\textbf{[$-$0.0536, $-$0.0392]}} & \twoline{$+$0.0018}{[$-$0.0752, $+$0.0950]} \\
\midrule
\multicolumn{4}{l}{\emph{UtilityLM (smooth) minus}}\\
\quad RUMBoost-PCUF & \twoline{$-$0.0102}{[$-$0.0412, $+$0.0301]} & \twoline{$+$0.0030}{[$-$0.0018, $+$0.0077]} & \twoline{\textbf{$+$0.0950}}{\textbf{[$+$0.0277, $+$0.2001]}} \\
\quad TasteNet & \twoline{$-$0.0179}{[$-$0.0393, $+$0.0029]} & \twoline{\textbf{$-$0.0106}}{\textbf{[$-$0.0161, $-$0.0055]}} & \twoline{\textbf{$-$0.1653}}{\textbf{[$-$0.2638, $-$0.0369]}} \\
\quad ResLogit & \twoline{\textbf{$-$0.0255}}{\textbf{[$-$0.0558, $-$0.0017]}} & \twoline{\textbf{$-$0.0105}}{\textbf{[$-$0.0153, $-$0.0057]}} & \twoline{$-$0.1222}{[$-$0.2203, $+$0.0106]} \\
\quad Linear MNL (reference) & \twoline{\textbf{$-$0.0727}}{\textbf{[$-$0.1108, $-$0.0404]}} & \twoline{\textbf{$-$0.0391}}{\textbf{[$-$0.0460, $-$0.0323]}} & \twoline{$-$0.0259}{[$-$0.0845, $+$0.0596]} \\
\quad UtilityLM (piecewise) & \twoline{$-$0.0007}{[$-$0.0127, $+$0.0105]} & \twoline{\textbf{$+$0.0073}}{\textbf{[$+$0.0048, $+$0.0099]}} & \twoline{$-$0.0277}{[$-$0.0751, $+$0.0246]} \\
\bottomrule
\end{tabular}
\end{table}

\subsection{Calibration and aggregate prediction}\label{sec:results-calibration}
\begin{figure}[tbp]
\centering
\includegraphics[width=0.65\linewidth]{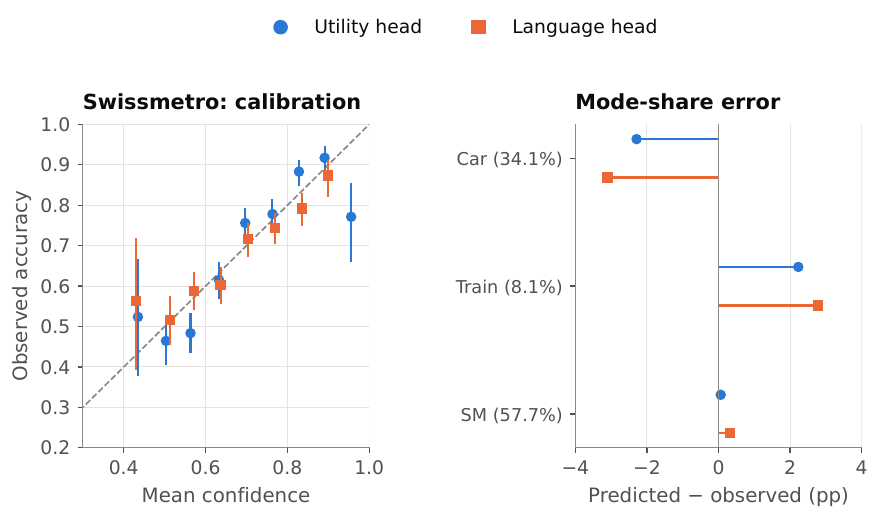}
\caption{Calibration and aggregate mode-share errors for the piecewise-linear formulation on Swissmetro. Left: 15-bin top-label reliability with nominal 95\% binomial Wilson intervals; bins with fewer than 30 records are omitted. Right: mean predicted probabilities minus observed shares in percentage points; observed shares appear beside the mode labels. Predictions use the complete test set without recalibration. Intervals are not cluster-adjusted.}
\label{fig:calibration}
\end{figure}

\begin{figure}[tbp]
\centering
\includegraphics[width=0.65\linewidth]{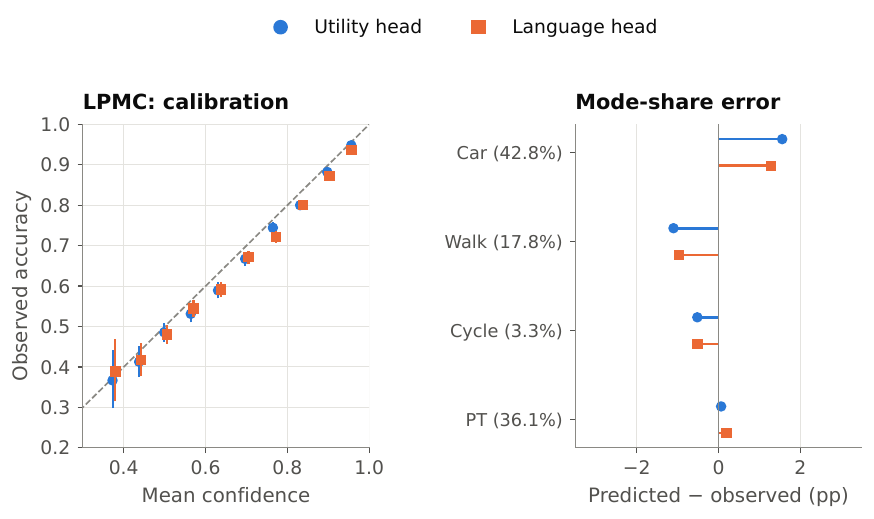}
\caption{Calibration and aggregate mode-share errors for the piecewise-linear formulation on LPMC. Left: 15-bin top-label reliability with nominal 95\% binomial Wilson intervals; bins with fewer than 30 records are omitted. Right: mean predicted probabilities minus observed shares in percentage points; observed shares appear beside the mode labels. Predictions use the complete test set without recalibration. Intervals are not cluster-adjusted.}
\label{fig:calibration-2}
\end{figure}

\begin{figure}[tbp]
\centering
\includegraphics[width=0.65\linewidth]{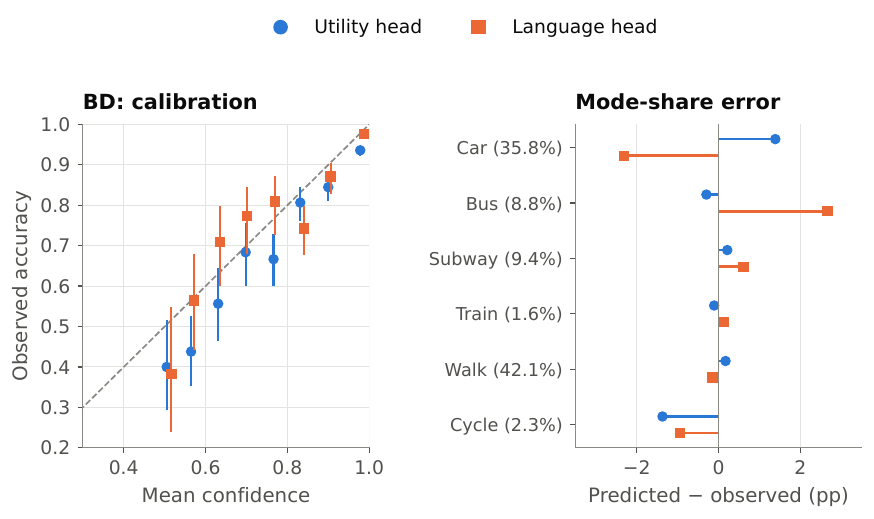}
\caption{Calibration and aggregate mode-share errors for the piecewise-linear formulation on Bridging Divides. Left: 15-bin top-label reliability with nominal 95\% binomial Wilson intervals; bins with fewer than 30 records are omitted. Right: mean predicted probabilities minus observed shares in percentage points; observed shares appear beside the mode labels. Predictions use the complete test set without recalibration. Intervals are not cluster-adjusted. The BD LM output is subject to the input-precision effect examined in \ref{app:bdlm}.}
\label{fig:calibration-3}\label{fig:calibration-last}
\end{figure}

The predicted probabilities also reproduce the aggregate distribution of choices across the three surveys. Mean predicted mode shares from the piecewise-linear utility head differ from observed shares by no more than 2.3 percentage points for any alternative (Figures~\ref{fig:calibration}--\ref{fig:calibration-last}). Classification accuracy is 69.9\% for Swissmetro, 74.2\% for LPMC and 82.2\% for BD, with the corresponding probability and calibration measures reported in Table~\ref{tab:calibration}.

Agreement is particularly close for the dominant BD modes: predicted car and walking shares are 37.2\% and 42.2\%, compared with observed shares of 35.8\% and 42.1\%. Cycling is less well represented, with a predicted share of 1.0\% against an observed 2.3\% (Appendix Table~\ref{tab:shares}). The model thus captures the main distribution of travel choices while leaving scope to improve prediction for less frequent alternatives.

\begin{table}[tbp]
\centering\scriptsize
\caption{Accuracy and probabilistic calibration on the holdouts. ECE uses 15 equal-width confidence bins; Brier is the multiclass squared-probability error. No recalibration is applied.}
\label{tab:calibration}
\setlength{\tabcolsep}{5pt}
\begin{tabular}{llrrr}
\toprule
Dataset & Output & Accuracy (\%) & Brier & ECE \\
\midrule
Swissmetro & UtilityLM (piecewise) utility head & 69.87 & 0.4046 & 0.0460 \\
Swissmetro & UtilityLM (piecewise) LM head & 68.58 & 0.4381 & 0.0256 \\
Swissmetro & UtilityLM (smooth) utility head & 70.79 & 0.4034 & 0.0284 \\
\addlinespace
LPMC & UtilityLM (piecewise) utility head & 74.19 & 0.3660 & 0.0260 \\
LPMC & UtilityLM (piecewise) LM head & 72.82 & 0.3882 & 0.0310 \\
LPMC & UtilityLM (smooth) utility head & 74.13 & 0.3696 & 0.0260 \\
\addlinespace
BD & UtilityLM (piecewise) utility head & 82.17 & 0.2697 & 0.0554 \\
BD & UtilityLM (piecewise) LM head\textsuperscript{b} & 91.14 & 0.1375 & 0.0246 \\
BD & UtilityLM (smooth) utility head & 81.79 & 0.2642 & 0.0403 \\
\bottomrule
\end{tabular}
\par\smallskip\begin{minipage}{\linewidth}\footnotesize
\textsuperscript{b}Affected by a formatting cue in the BD inputs (\ref{app:bdlm}).
\end{minipage}
\end{table}

\subsection{Contributions of language supervision and joint estimation}\label{sec:results-lm}\label{sec:results-joint}
The ablation experiments identify gains from both language supervision and joint estimation on LPMC (Table~\ref{tab:controls}). Removing the language objectives increases utility cross-entropy from 0.6672 to 0.6789, a difference of 0.0117 with a 95\% interval of $[0.0088,0.0146]$. Estimating the same architecture separately on LPMC gives a loss of 0.6718, corresponding to a joint-estimation improvement of 0.0046 with an interval of $[0.0021,0.0072]$. These findings persist in the equal-duration comparisons, and the joint-estimation gain also remains under equal household weighting.

Language supervision also produces modest reductions in predictive loss on Swissmetro and BD. For these two surveys, separate estimation yields slightly lower cross-entropy than joint estimation. The paired confidence intervals encompass zero in both comparisons. The clearest predictive gains are observed on LPMC, where both language supervision and joint estimation improve predictive performance. These findings demonstrate that information learned across heterogeneous surveys can contribute to prediction within an individual survey, with the magnitude of the benefit varying across settings. The language ablation captures the combined contribution of next-token prediction, language-choice supervision and distributional alignment.

\begin{table}[tbp]
\centering
\scriptsize
\caption{Utility CEL of the piecewise-linear formulation and two ablations on the holdouts: without the LM losses, and estimated separately for each survey. Ablations use development-selected durations. Differences are ablation minus the piecewise-linear formulation; positive values favour the piecewise-linear formulation.}
\label{tab:controls}
\begin{tabular}{lrrr}
\toprule
 & Swissmetro & LPMC & BD\\
\midrule
Joint model with LM losses & 0.6879 & 0.6672 & 0.4993\\
Without LM losses & 0.6888 & 0.6789 & 0.5016\\
Separate estimation by survey & 0.6821 & 0.6718 & 0.4899\\
\midrule
Without LM losses, difference & $+$0.0009 & $+$0.0117 & $+$0.0024\\
Separate estimation, difference & $-$0.0059 & $+$0.0046 & $-$0.0093\\
\bottomrule
\end{tabular}
\end{table}

\subsection{Continuous marginal responses}\label{sec:results-smoothing}
\begin{figure}[htbp]
\centering
\includegraphics[width=0.65\linewidth,keepaspectratio]{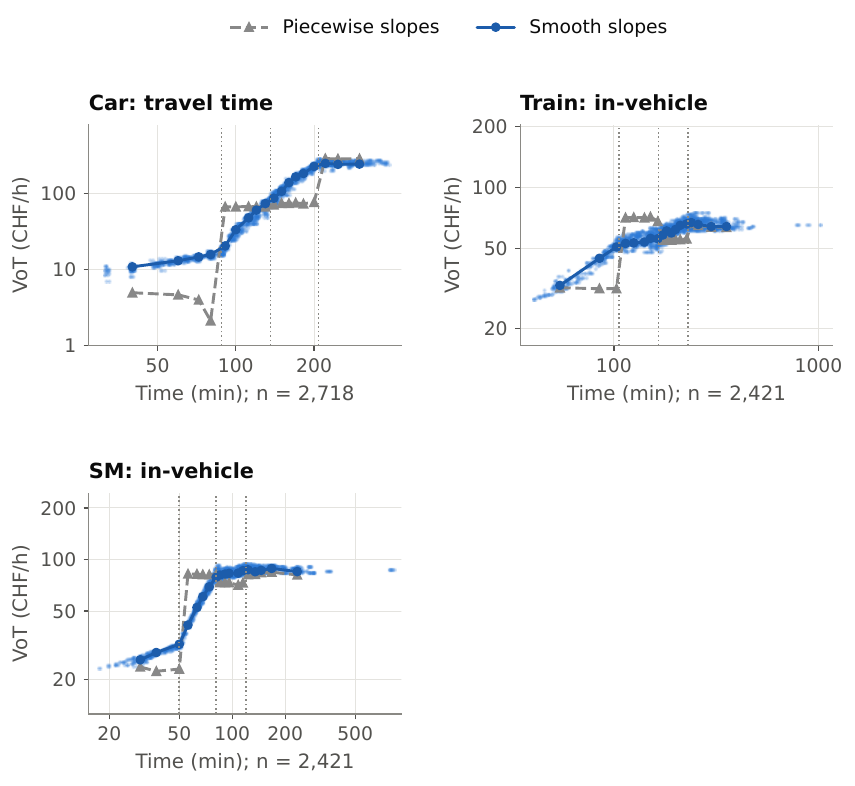}
\caption{Swissmetro. Component-specific value of time for the piecewise-linear formulation (grey dashed lines and triangles) and the smooth formulation (blue points and lines). Points represent all eligible smooth-model observations without display caps. Lines connect medians within up to 18 equal-count bins containing at least 25 observations; vertical lines mark the common time knots. Both axes are logarithmic.}
\label{fig:vot-smooth}
\end{figure}

\begin{figure}[htbp]
\centering
\includegraphics[width=0.65\linewidth,keepaspectratio]{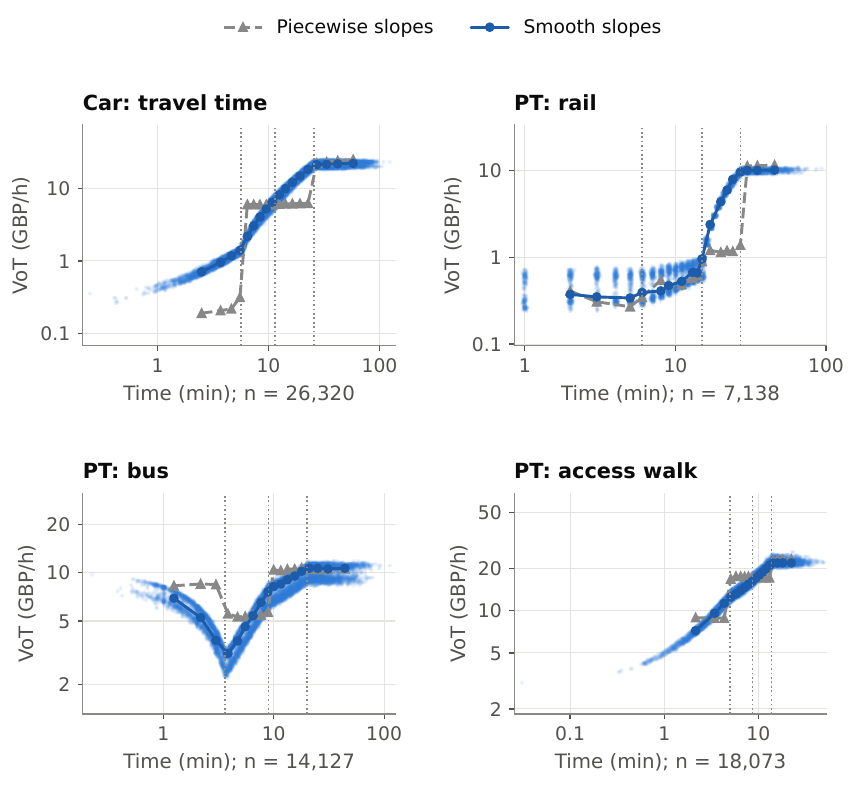}
\caption{LPMC. Component-specific value of time for the piecewise-linear formulation (grey dashed lines and triangles) and the smooth formulation (blue points and lines). Points represent all eligible smooth-model observations without display caps. Lines connect medians within up to 18 equal-count bins containing at least 25 observations; vertical lines mark the common time knots. Both axes are logarithmic.}
\label{fig:vot-smooth-2}
\end{figure}

\begin{figure}[htbp]
\centering
\includegraphics[width=0.65\linewidth,keepaspectratio]{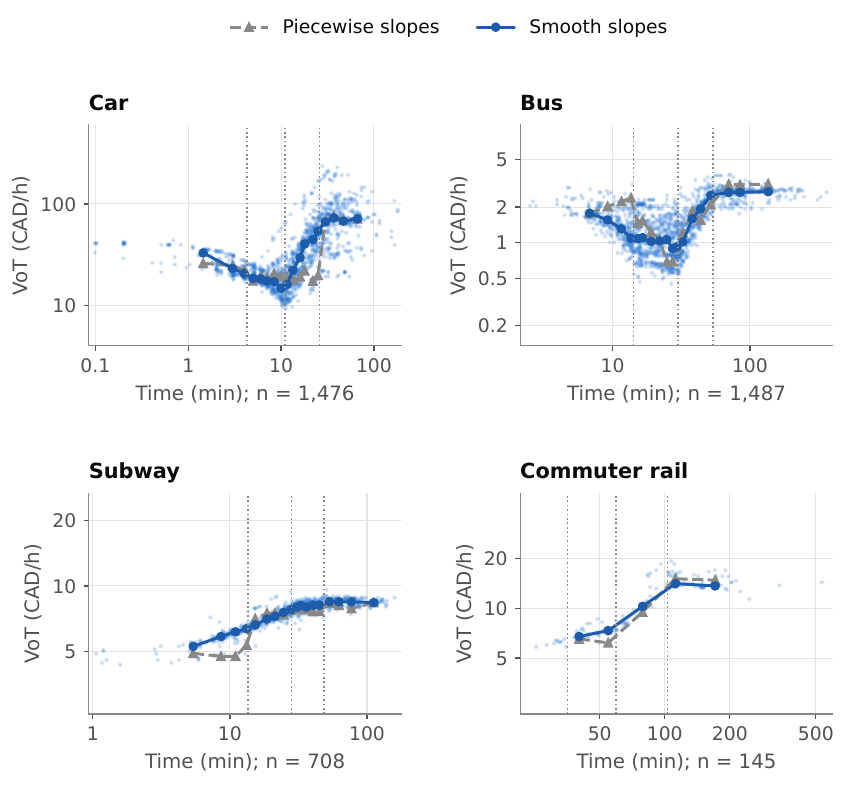}
\caption{BD. Component-specific value of time for the piecewise-linear formulation (grey dashed lines and triangles) and the smooth formulation (blue points and lines). Points represent all eligible smooth-model observations without display caps. Lines connect medians within up to 18 equal-count bins containing at least 25 observations; vertical lines mark the common time knots. Both axes are logarithmic.}
\label{fig:vot-smooth-3}\label{fig:vot-smooth-last}
\end{figure}

The smooth formulation provides continuous marginal utilities while retaining predictive performance close to that of the piecewise-linear formulation. Its effect is most apparent in the relationship between travel time and the estimated value of time (VoT), shown in Figures~\ref{fig:vot-smooth}--\ref{fig:vot-smooth-last}. The piecewise-linear formulation produces abrupt changes between time segments, whereas the smooth formulation represents the change in marginal valuation continuously. For Swissmetro and LPMC car, the maximum near-knot median ratios fall from approximately 31 and 27 to 1.6 and 1.4, respectively (Table~\ref{tab:smoothvot}). These distributional comparisons also reflect differences in traveller context, but illustrate the reduced concentration of valuations around the segment boundaries.

Predictive differences between the formulations remain modest. Relative to the piecewise-linear formulation, cross-entropy decreases by 0.0007 on Swissmetro and 0.0277 on BD and increases by 0.0073 on LPMC; only the LPMC difference has a paired interval excluding zero. Because the formulations are estimated separately, these comparisons describe their fitted performance rather than isolating interpolation as the sole source of change. Analytical derivatives and finite-change scenarios satisfy the numerical and directional checks specified in the methodology. The following behavioural analysis therefore uses the smooth formulation.


\begin{table}[tbp]
\centering
\scriptsize
\setlength{\tabcolsep}{4pt}
\caption{Value of time (VoT) of the piecewise-linear and smooth formulations on all eligible held-out records (uncapped; survey currency per hour). Near-knot ratio: the largest ratio, in either direction, between the median VoT of records just above and just below a knot (own time within 15\% of the knot). Segment $R^2$: share of the variance of $\log_{10}$ VoT explained by the knot segment of the record\textquotesingle s own time.}
\label{tab:smoothvot}
\begin{tabular}{lrrrrrrrl}
\toprule
 & & \multicolumn{2}{c}{Near-knot ratio} & \multicolumn{2}{c}{Segment $R^2$} & \multicolumn{2}{c}{Median VoT} & Smooth \\
\cmidrule(lr){3-4}\cmidrule(lr){5-6}\cmidrule(lr){7-8}
Component & $N$ & Piecewise & Smooth & Piecewise & Smooth & Piecewise & Smooth & p10--p90 \\
\midrule
\multicolumn{9}{l}{\emph{Swissmetro (CHF/h)}}\\
Car time & 2,718 & 31.1$\times$ & 1.6$\times$ & 0.98 & 0.92 & 70.8 & 81.1 & 13.7--247 \\
Train in-vehicle & 2,421 & 2.3$\times$ & 1.1$\times$ & 0.91 & 0.72 & 58.9 & 59.1 & 47.0--67.0 \\
SM in-vehicle & 2,421 & 3.7$\times$ & 1.3$\times$ & 0.99 & 0.88 & 78.6 & 81.0 & 30.1--88.5 \\
\midrule
\multicolumn{9}{l}{\emph{LPMC (GBP/h)}}\\
Car time & 26,320 & 27.3$\times$ & 1.4$\times$ & 0.98 & 0.92 & 6.09 & 7.21 & 1.02--22.2 \\
PT rail in-vehicle & 7,138 & 9.5$\times$ & 2.5$\times$ & 0.94 & 0.92 & 1.03 & 0.97 & 0.34--10.1 \\
PT bus in-vehicle & 14,127 & 1.9$\times$ & 1.1$\times$ & 0.74 & 0.66 & 8.16 & 7.40 & 3.58--10.8 \\
PT access walk & 18,073 & 2.0$\times$ & 1.1$\times$ & 0.97 & 0.84 & 17.4 & 16.7 & 10.2--22.0 \\
PT interchange & 6,493 & 2.1$\times$ & 1.1$\times$ & 0.92 & 0.68 & 10.1 & 12.1 & 9.86--15.4 \\
\midrule
\multicolumn{9}{l}{\emph{BD (CAD/h)}}\\
Car time & 1,476 & 4.2$\times$ & 1.2$\times$ & 0.69 & 0.56 & 24.3 & 25.6 & 15.2--76.6 \\
Bus time & 1,487 & 2.0$\times$ & 1.2$\times$ & 0.44 & 0.47 & 1.78 & 1.51 & 0.77--2.68 \\
Subway time & 708 & 1.5$\times$ & 1.0$\times$ & 0.69 & 0.79 & 7.44 & 7.81 & 5.88--8.59 \\
Train time & 145 & 1.6$\times$ & 1.1$\times$ & 0.88 & 0.81 & 9.63 & 10.3 & 6.60--15.9 \\
\bottomrule
\end{tabular}
\end{table}

\subsection{Behavioural responses and values of time}\label{sec:results-behaviour}
\begin{figure}[p]
\centering
\includegraphics[width=0.65\linewidth,keepaspectratio]{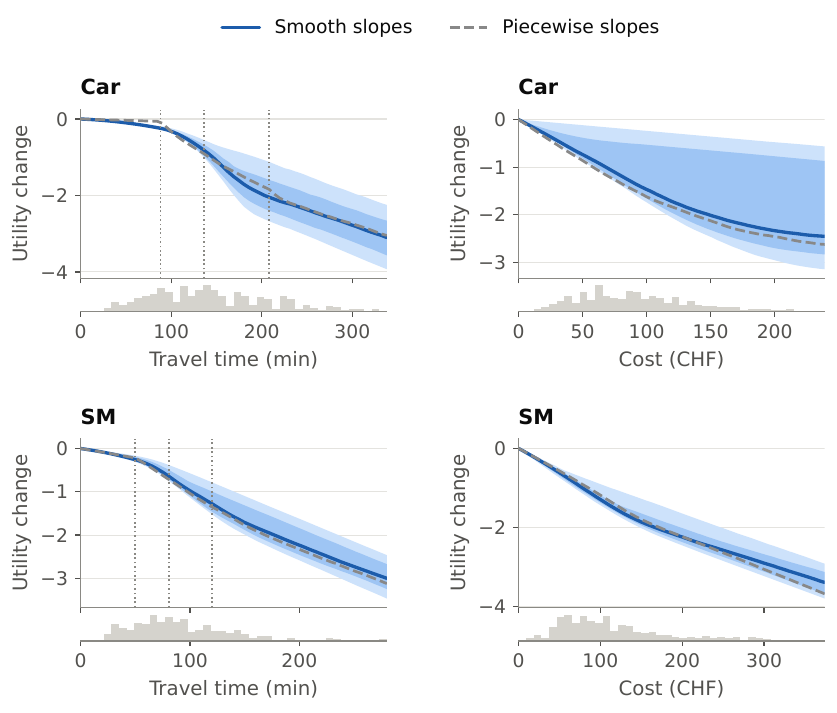}
\caption{Swissmetro. Utility responses as each attribute increases from zero, with other inputs held at their observed values. Solid blue lines show median responses for the smooth formulation, with interquartile and 10th--90th percentile bands. Dashed grey lines show median responses for the piecewise-linear formulation on the same records. Dotted lines mark time knots and grey bars show attribute distributions. LPMC public-transport components vary proportionally using each record's component mix. Samples comprise all 2,718 Swissmetro test records and random samples of 400 LPMC and 420 BD records.}
\label{fig:utilities}
\end{figure}

\begin{figure}[p]
\centering
\includegraphics[width=0.65\linewidth,keepaspectratio]{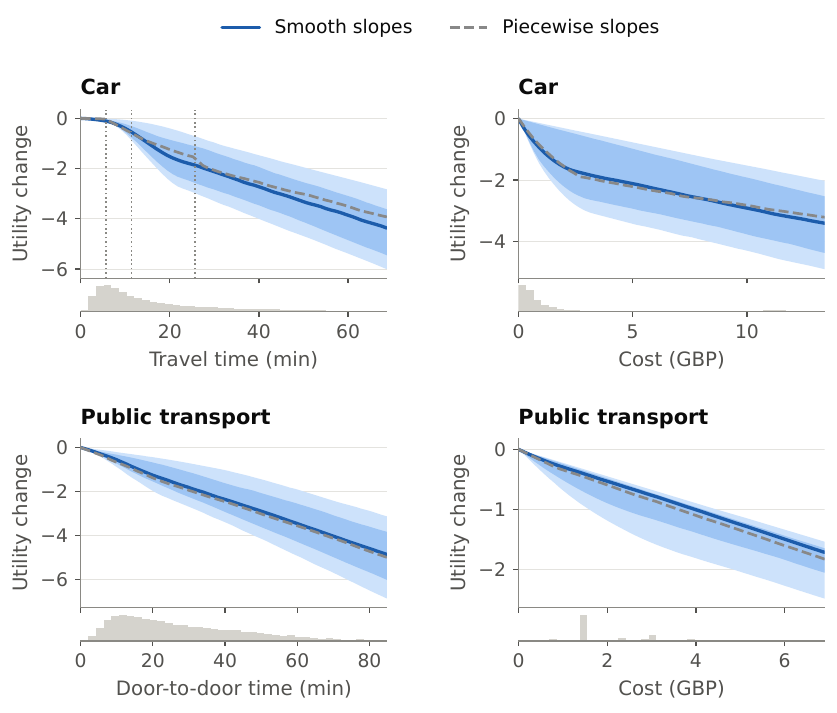}
\caption{LPMC. Utility responses as each attribute increases from zero, with other inputs held at their observed values. Solid blue lines show median responses for the smooth formulation, with interquartile and 10th--90th percentile bands. Dashed grey lines show median responses for the piecewise-linear formulation on the same records. Dotted lines mark time knots and grey bars show attribute distributions. LPMC public-transport components vary proportionally using each record's component mix. Samples comprise all 2,718 Swissmetro test records and random samples of 400 LPMC and 420 BD records.}
\label{fig:utilities-2}
\end{figure}

\begin{figure}[p]
\centering
\includegraphics[width=0.65\linewidth,keepaspectratio]{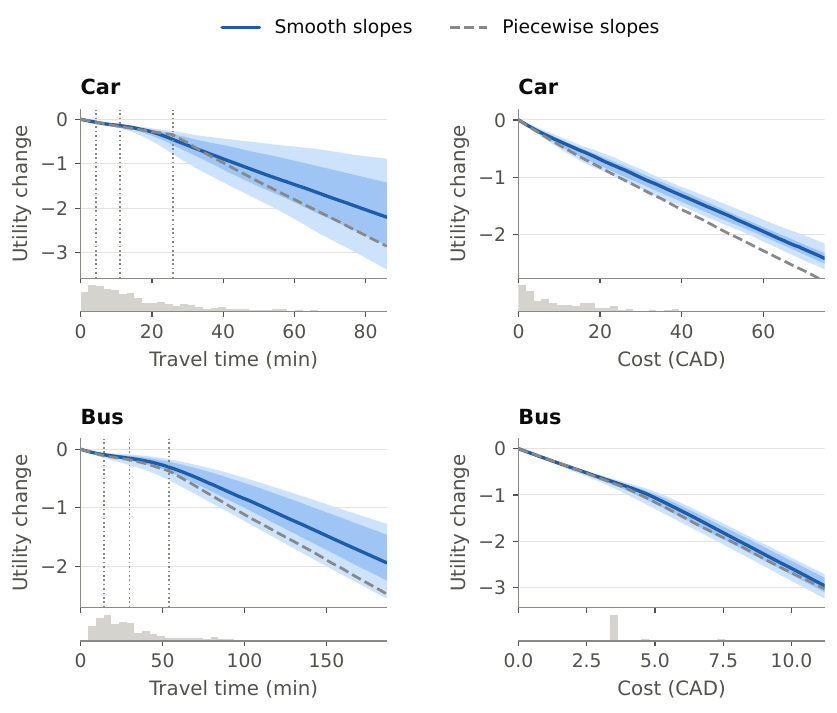}
\caption{BD. Utility responses as each attribute increases from zero, with other inputs held at their observed values. Solid blue lines show median responses for the smooth formulation, with interquartile and 10th--90th percentile bands. Dashed grey lines show median responses for the piecewise-linear formulation on the same records. Dotted lines mark time knots and grey bars show attribute distributions. LPMC public-transport components vary proportionally using each record's component mix. Samples comprise all 2,718 Swissmetro test records and random samples of 400 LPMC and 420 BD records.}
\label{fig:utilities-3}\label{fig:utilities-last}
\end{figure}

\paragraph{Utility responses}
The estimated utility functions capture nonlinear service responses and variation among travellers (Figures~\ref{fig:utilities}--\ref{fig:utilities-last}). Differences in curve slopes indicate that marginal sensitivity depends on both the service level and the observed context. The piecewise-linear and smooth formulations have similar median utility responses for Swissmetro and LPMC, while their differences are more pronounced for BD car and bus time. Complete curves and marginal-utility distributions are reported in Appendix Figures~\ref{fig:utilities-all}--\ref{fig:utilities-all-last} and Table~\ref{tab:allbetas}.

\begin{figure}[tbp]
\centering
\includegraphics[width=0.65\linewidth]{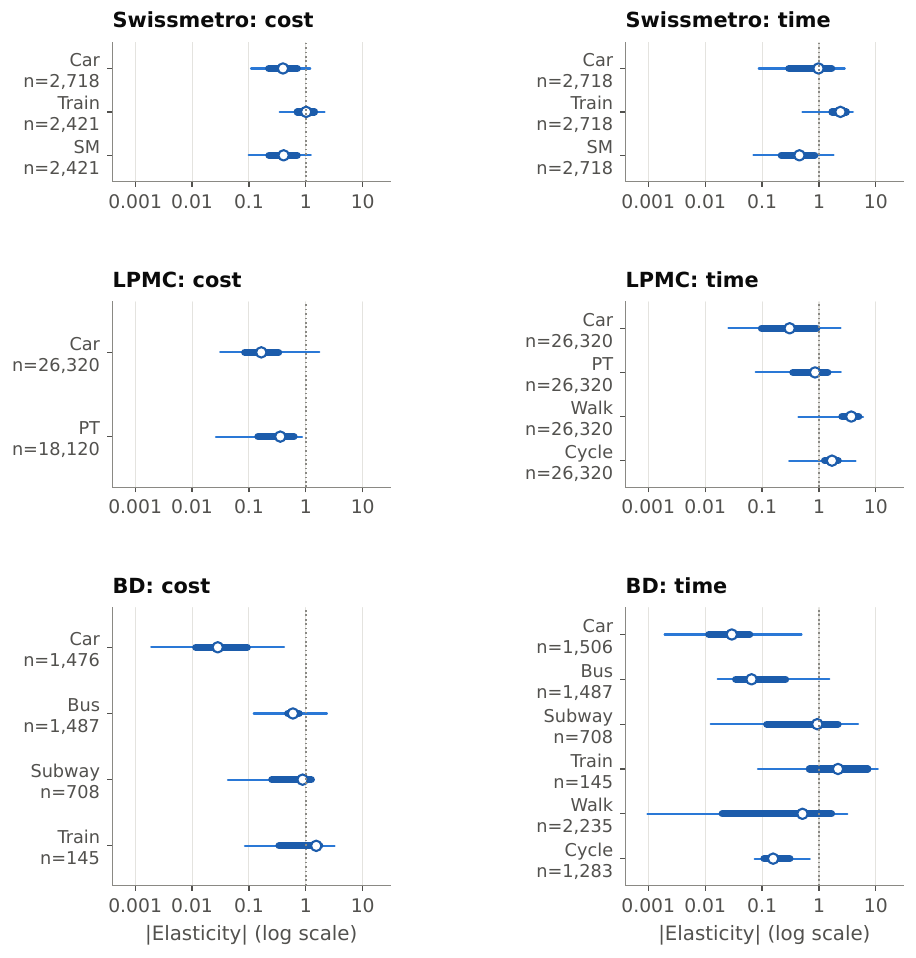}
\caption{Magnitudes of own-choice probability elasticities for the smooth formulation, shown on a logarithmic scale. Points indicate medians, thick bars the interquartile range, and thin bars the 5th--95th percentile range; the dashed line marks unit elasticity. Cost elasticities require positive observed cost, and time elasticities vary all observed minute components proportionally. The number of records ($n$) appears beside the mode labels.}
\label{fig:elasticity}
\end{figure}

\paragraph{Choice-probability responses}
The elasticities translate these utility responses into changes in predicted travel choices (Figure~\ref{fig:elasticity}). LPMC public transport is more responsive to proportional changes in time and cost than car: median time and cost elasticities are $-0.854$ and $-0.356$ for public transport, compared with $-0.305$ and $-0.165$ for car. Swissmetro car shows stronger responses, with corresponding elasticities of $-0.981$ and $-0.396$.

BD car is comparatively insensitive around the observed service levels. Its median time and cost elasticities are approximately $-0.029$ and $-0.028$, and a 10\% increase in time or cost reduces mean predicted car probability by 0.47 and 0.38 percentage points, respectively, over the eligible observations. These results show that the model can represent substantial differences in responsiveness across settings within the common utility structure. Own-choice elasticities tend to be smaller for short trips and for travellers who are already very likely to choose car, so low values do not by themselves imply that BD travellers disregard time or cost. The complete elasticity distributions are reported in Appendix Table~\ref{tab:allelasticities}.

\paragraph{Monetary valuations of time}
Costs are not converted between currencies. Each survey's costs enter Equation~\eqref{eq:generalized-cost} in their original currency (CHF, GBP or CAD) and are normalized within that survey by the scaling factor $S_{di}$, and the cost transformation $G_{di}$ is survey-specific, so joint estimation does not require a common monetary unit. Values of time are therefore expressed in each survey's currency per hour, at that survey's price level, and are compared with benchmarks from the same survey rather than across surveys. Component-specific values of time distinguish service improvements that would otherwise be combined under a single travel-time measure. For LPMC public transport, median valuations are 0.97~GBP/h for rail time, 7.40~GBP/h for bus time, 16.7~GBP/h for access walking and 12.1~GBP/h for interchange time. The fitted model therefore assigns greater monetary value to reductions in access and interchange time than to reductions in in-vehicle time. This ordering points to station access and interchange as promising targets for service improvement. It is also consistent with conventional choice models for BD, in which walking and access time is valued about 30\% above in-vehicle time \citep{alsaleh2026mobility}. The median LPMC car value is 7.21~GBP/h.

Swissmetro median valuations are 81.1~CHF/h for car, 59.1~CHF/h for train and 81.0~CHF/h for SM in-vehicle time. These are broadly comparable with the corresponding PCUF estimates of 76.6, 64.6 and 91.8~CHF/h and with the 67 to 73~CHF/h reported in the original study, whose authors consider such values plausible for long-distance trips \citep{bierlaire2001swissmetro}. Since PCUF and the original models were estimated on this survey alone, the agreement indicates that one model can serve three surveys while preserving the time--cost trade-offs of Swissmetro travellers. For LPMC, the smooth-model medians range from 0.6 to 1.3 times the PCUF values. Similarly low rail valuations are obtained with PCUF and have been reported in previous applications of RUMBoost to LPMC \citep{salvade2025}, indicating that this pattern also emerges under survey-specific estimation. Linear MNL gives higher LPMC values under one constant trade-off for every trip, whereas the nonlinear functions allow the trade-off to vary with travel conditions.

The distributions also reveal variation with trip duration. Swissmetro car segment medians rise from 13.8~CHF/h below the first knot to 245~CHF/h beyond the last, while LPMC car medians rise from 1.0 to 22.0~GBP/h. The smooth specification makes these changes continuous. The estimated distributions indicate higher median valuations of travel-time savings among longer journeys, illustrating the ability of the nonlinear specification to accommodate variation in monetary trade-offs across trip durations and traveller characteristics. PCUF medians also rise across the first three duration groups in both surveys, although less steeply and with a decline for the longest trips. The direction is therefore better supported than the exact size of the increase.

For BD, median time--cost ratios are 25.6~CAD/h for car, 1.51 for bus, 7.81 for subway and 10.3 for train. The car value is consistent with the 26.0 to 28.3~CAD/h estimated for in-vehicle time from the same survey with conventional choice models \citep{alsaleh2026mobility}. Differences in the measurement of chosen and non-chosen travel times limit their interpretation as willingness-to-pay estimates. These values are therefore reported as implications of the fitted utility functions, with the complete distributions and sample support provided in Appendix Tables~\ref{tab:allvot}--\ref{tab:voteligibility} and Figures~\ref{fig:vot}--\ref{fig:vot-last}.

\section{Discussion}\label{sec:discussion}
\subsection{Joint learning from heterogeneous travel surveys}
The principal finding here is that spatially and temporally distinct surveys can support one jointly estimated mode choice model while retaining their different information structures. Swissmetro, LPMC and BD describe different populations, transport systems and choice settings, yet their observations are processed through a common survey language and shared decoder. Competitive prediction on Swissmetro and LPMC demonstrates that this integration can be achieved while preserving the performance expected of survey-specific choice models. The ablations further identify a benefit from joint estimation on LPMC, providing empirical support for sharing learned representations across survey settings.

The practical value of this approach extends beyond pooling larger numbers of observations. Surveys often contain complementary information that is lost when harmonization is restricted to variables available in every dataset. Explicit field identities and missing-value representations allow these characteristics to remain available where observed, while the utility specification preserves survey-specific units and service definitions. One fitted system can consequently support choice prediction and conditional service scenarios across the represented settings through a consistent modelling interface.

An important consideration in joint estimation is the extent to which behavioural relationships can be shared across populations while accommodating differences in local travel behaviour. UtilityLM addresses this through the interaction of a shared representation with survey-specific utility components. The decoder conditions its representation on the observed characteristics of travellers and trips, retaining information that may be specific to a particular survey. For example, BD contributes 45 contextual fields, including information on household circumstances, the built environment and individual well-being, compared with 12 fields in each of Swissmetro and LPMC. These characteristics remain available to the model even when they are absent from the other surveys.

Within the utility specification, shared parameters are complemented by survey-specific slope adjustments, numerical scales and missingness offsets, allowing sensitivity to service attributes to vary across settings. Regularization controls the extent of these deviations from the shared parameters. This structure accommodates heterogeneity associated with differences in transport systems, socioeconomic conditions, demographics and local travel patterns. Since geography, survey period and measurement design vary jointly across the three datasets, their individual contributions to the estimated behavioural differences cannot be separately identified. Extending the utility specification to incorporate latent constructs, as in integrated choice and latent variable models \citep{benakiva2002integration,atasoy2013attitudes}, would provide a further means of representing differences in attitudes and perceptions across populations.

The distribution of predictive gains also depends on the estimation objective. BD contributes less weight to the choice losses than the two public benchmarks, while providing a considerably richer set of context fields. The framework accommodates this information, although the present experiments do not separately identify how survey weighting, field coverage and measurement quality affect performance. The results suggest that the balance between shared learning and survey-specific fit is an important consideration when assembling a joint model.

Language supervision provides an additional means of learning from this heterogeneous information. Its predictive contribution on LPMC indicates that supervision from the survey sequences can improve the context representation used by the utility model. At the same time, the utility specification determines the directional properties of service responses. The two learning components therefore have complementary roles: language objectives support representation learning, while the explicit utility structure connects the learned representation to transport behaviour.

\subsection{Implications for transport analysis}
The framework supports behavioural analysis within the same system used for prediction. Component-specific marginal utilities and monetary trade-offs distinguish in-vehicle, access and interchange time, while probability elasticities describe how these preferences translate into changes in predicted mode choice. These outputs provide a basis for examining fare and travel-time scenarios across the survey settings without maintaining a separate modelling architecture for each dataset.

The smooth formulation strengthens this application by providing continuous marginal responses. This is useful when evaluating incremental service changes, for which abrupt changes in valuation at predefined knots can complicate interpretation. The empirical comparisons show that continuous responses can be obtained with relatively small differences in predictive performance, although the separately estimated formulations also differ in their fitted preference patterns.

The behavioural results illustrate why response direction and magnitude require separate assessment. Nonlinear utility functions capture variation that a common linear coefficient would suppress, including differences among public-transport components and across trip durations. However, the high Swissmetro car valuations and low LPMC rail valuations show that flexible specifications still require substantive interpretation. Comparisons with PCUF provide useful reference points, while independent evidence on travellers' monetary trade-offs would strengthen their use in policy appraisal.

The practical motivation for joint estimation arises when travel demand analysis draws on multiple surveys collected across locations or successive periods. Models estimated independently for each survey, including mixed logit \citep{train2009} and recent formulations combining machine learning with economic theory \citep{sifringer2020,han2022,wong2021,salvade2025}, can provide detailed representations of local travel behaviour. Independent estimation, however, requires each model to learn the relationships between traveller characteristics, trip conditions and mode choice from its own observations. A shared representation provides an opportunity to learn recurring relationships across survey programmes while retaining the information collected specifically within each setting. The improvement observed on LPMC under joint estimation, relative to the same architecture estimated exclusively on London observations, provides empirical evidence of this benefit.

For transport planning, the resulting model provides a consistent basis for examining service changes across settings with different transport systems and survey designs. An analyst interested in the sensitivity of car use to changes in travel time, for example, can evaluate the same proportional change across the three surveys while preserving the competing alternatives, service attributes and traveller characteristics observed in each. The estimated median car travel-time elasticities of $-0.981$ for Swissmetro, $-0.305$ for LPMC and $-0.029$ for BD illustrate the range of behavioural responses accommodated within a single fitted specification. Similarly, the representation of individual public transport components permits the evaluation of improvements in access, interchange and in-vehicle time wherever these components are observed. This capability is particularly relevant to comparative transport analysis, where consistency in modelling methodology and sensitivity to local conditions are both desirable.

The development of a shared model entails additional considerations regarding the representation of survey attributes, the allocation of training observations and the relative contribution of each survey to estimation. The empirical results indicate that the predictive benefits of sharing vary across surveys, highlighting the importance of evaluating performance within each setting. Once established, the common survey language and utility architecture provide a reusable basis for incorporating additional surveys and successive survey waves through appropriate data mappings and estimation of survey-specific components. This creates opportunities for the cumulative development of travel demand models as new evidence becomes available, including in settings where the amount of locally collected information is limited.

\subsection{Spatial and temporal transferability}
An important consideration in developing a model across heterogeneous travel surveys is its transferability across geographical contexts and periods \citep{fox2014}. The chronological partition of LPMC provides an assessment of temporal transferability within an established survey setting, with the model estimated using observations from the first two years and evaluated on the third. The joint estimation of Swissmetro, LPMC and BD further demonstrates the capacity of a single model to represent geographically distinct populations, transport systems and choice environments.

The potential for spatial transferability was also explored through preliminary zero-shot evaluations of the language-modelling head on external survey data excluded from estimation. These evaluations indicated that reliable prediction in previously unseen settings requires further methodological development.

An important direction for future research is therefore to investigate how the representations learned across heterogeneous surveys can facilitate adaptation to new locations with limited local observations. In particular, training strategies incorporating in-context learning could allow the model to condition its predictions on a small sample of observed choices from a new setting, potentially reducing the amount of local data required to develop a mode choice model.

\subsection{Scope and further development}
The study evaluates joint estimation across three observed survey settings to establish whether one model can represent several settings without losing predictive performance or behavioural consistency relative to models estimated for each survey. Applying the framework to additional locations or survey waves would require appropriate mappings for new fields and alternatives, followed by estimation or adaptation. Its explicit treatment of missing information facilitates this extension, but does not recover unobserved values or eliminate the effects of informative missingness. Establishing spatial and temporal transferability, as discussed in the previous subsection, is therefore the principal next step in extending shared survey learning to new places and periods.

The empirical evidence is conditional on the fitted specifications and the retrospective evaluation design described in Section~\ref{sec:design}. Independent evaluation samples and repeated estimation would help assess sensitivity to model development and training variation. For BD, the limited number of test respondents and differences in travel-time measurement warrant particular care, while the recording-precision diagnostic in~\ref{app:bdlm} qualifies interpretation of the language-head score.

Further applications could examine how survey weighting affects the distribution of benefits, and whether richer traveller histories or contextual information improve prediction and behavioural representation. Together with evaluation across additional survey waves, these extensions would develop the framework's capacity to accumulate complementary travel evidence within a common mode choice model.

\section{Conclusions}\label{sec:conclusion}
This paper presents UtilityLM, a utility-grounded framework for jointly modelling travel mode choices from spatially and temporally heterogeneous surveys, as a first step towards a foundation model for travel behaviour. A common survey language retains shared and survey-specific variables, including explicitly missing fields, while complementary language-modelling and RUM-based utility heads connect representation learning to choice prediction and behavioural analysis. The contribution lies in estimating these components jointly within one model, allowing complementary survey evidence to be used without restricting every dataset to the same observed variables. Survey-specific utility terms and context-dependent representations allow behaviour to differ between settings, while shared parameters capture regularities common to them.

Evaluation on Swissmetro, LPMC and BD demonstrates the scope of this integration. Although one model represents all three surveys, it achieves predictive performance competitive with leading hybrid models that embed machine learning within random utility theory and are estimated separately for Swissmetro and LPMC, and it clearly improves on a linear multinomial logit model for both surveys. Because the utility head retains the multinomial logit structure, this accuracy is accompanied by the explicit utility functions and behavioural outputs of a conventional choice model. Within-architecture comparisons identify gains from language supervision and joint estimation on LPMC. The smooth utility formulation additionally provides continuous marginal responses, component-specific values of time and choice-probability elasticities for examining transport service changes.

The framework has practical implications for several groups. For travel behaviour researchers, it shows that surveys with different questionnaires, choice sets and currencies can be modelled jointly without first reducing them to a common set of variables, so that information collected by only one survey still contributes to the shared model. For planners and transport agencies, one estimated system provides predictions, choice-probability elasticities and component-specific values of time for several settings through a single specification, supporting consistent scenario analysis across the settings it represents. For model developers, the utility head shows how flexible learned representations can be combined with the behavioural structure required for transport appraisal.

The present study is limited to mode choice across three surveys, and its evaluation is retrospective, with BD represented by a small number of test respondents. These limits define clear directions for further work. First, the survey corpus can be enlarged with additional surveys and survey waves, where the benefits of a shared representation are expected to be greatest. Second, spatial and temporal transferability can be tested by predicting surveys and periods excluded from estimation, including training regimes with in-context learning that condition on a few observed choices from a new setting. Third, because the survey language represents each record as a sequence, the framework can be extended beyond mode choice to destination and departure-time choice and to activity generation and scheduling, where the sequence can encode a full activity chain and each decision can be given its own utility specification.

The broader contribution of this research lies in establishing a common modelling architecture through which evidence on travel behaviour can accumulate across geographically and temporally distinct survey programmes. By representing heterogeneous survey records within a shared language and grounding choice prediction in random utility theory, UtilityLM enables information collected under different survey designs to contribute to a single mode choice model while preserving the characteristics required for local behavioural analysis. The empirical results demonstrate that this integration can be achieved with predictive performance competitive with specialized models on Swissmetro and LPMC and can improve prediction through the sharing of information across surveys. These capabilities provide a foundation for the progressive incorporation of new travel surveys and for the development of transferable travel demand models that can draw on an expanding body of behavioural evidence.

\section*{Data availability}
The Swissmetro and London Passenger Mode Choice data are available from their original sources \citep{bierlaire2001swissmetro,hillel2018modechoice}. The Bridging Divides data include detailed location traces and are not publicly available because of participant privacy and research ethics restrictions. The code, the travel-language vocabulary and the trained model weights will be released in the LiTrans laboratory GitHub repository upon publication. A synthetic dataset in the Bridging Divides format, which reproduces the survey's field structure without participant information, will also be provided so that the full pipeline can be run end to end.

\section*{Authorship contribution statement}
The authors confirm their contributions as follows: \textbf{Tareq Alsaleh}: Conceptualization, Methodology, Data curation, Investigation, Formal analysis, Software, Visualization, Writing - original draft, and Writing - review \& editing. \textbf{Bilal Farooq}: Conceptualization, Methodology, Investigation, Funding acquisition, Project administration, Resources, Supervision, and Writing - review \& editing.

\appendix
\counterwithin*{figure}{section}
\counterwithin*{table}{section}
\section{Complete DSL examples and implementation settings}\label{app:dsl}
The following examples show one record from each survey after canonicalization and the applicable Swissmetro cost correction. The Swissmetro and LPMC examples reproduce the first retained training record, with the Swissmetro alternative shown as \texttt{sm}, while the BD example is a synthetic record in the same format, used to protect data privacy. All three retain the complete profile and missing-value fields. The choice following the arrow supplies the supervised target, with its value excluded from the preceding prediction state.

\begin{figure}[!ht]
\begin{lstlisting}
age=3 gen=1 inc=2 nbcar=na license=na pass=0 hh_size=na child=na area_walk=na area_pt=na area_safe=na bike_access=na car_access=na escooter=na area_cycle=na area_scooter=na edu=na employ=na hh_fulltime=na marital=na dwelling_type=na dwelling_tenure=na born_ca=na time_ca=na status_ca=na integ_econ=na integ_social=na integ_civic=na integ_health=na belong_prov=na belong_local=na belong_ca=na community_rely=na volunteer=na community_org=na family_doctor=na healthcare_met=na life_satisfaction=na stress_free=na first_class=0 ticket_type=1 who_pays=1 luggage=0 survey_group=2 survey_mode=0 sm_seats=0 fueltype=na faretype=na | d=na purp=work season=na weather=na depart=na city=na dow=na start_hr=na | car: t=117 c=65 a=1 train: t=112 c=48 a=1 wait=60 he=120 sm: t=63 c=52 a=1 wait=10 he=20 -> {"choice": "sm"}
\end{lstlisting}
\caption{Complete Swissmetro canonical training DSL.}
\end{figure}
\begin{figure}[!ht]
\begin{lstlisting}
age=3 gen=1 inc=2 nbcar=na license=na pass=0 hh_size=na child=na area_walk=na area_pt=na area_safe=na bike_access=na car_access=na escooter=na area_cycle=na area_scooter=na edu=na employ=na hh_fulltime=na marital=na dwelling_type=na dwelling_tenure=na born_ca=na time_ca=na status_ca=na integ_econ=na integ_social=na integ_civic=na integ_health=na belong_prov=na belong_local=na belong_ca=na community_rely=na volunteer=na community_org=na family_doctor=na healthcare_met=na life_satisfaction=na stress_free=na first_class=0 ticket_type=1 who_pays=1 luggage=0 survey_group=2 survey_mode=0 sm_seats=0 fueltype=na faretype=na | d=na purp=work season=na weather=na depart=na city=na dow=na start_hr=na -> 
\end{lstlisting}
\caption{The corresponding filtered Swissmetro utility context.}
\end{figure}
\begin{figure}[!ht]
\begin{lstlisting}
age=5 gen=1 inc=na nbcar=2 license=1 pass=na hh_size=na child=na area_walk=na area_pt=na area_safe=na bike_access=na car_access=na escooter=na area_cycle=na area_scooter=na edu=na employ=na hh_fulltime=na marital=na dwelling_type=na dwelling_tenure=na born_ca=na time_ca=na status_ca=na integ_econ=na integ_social=na integ_civic=na integ_health=na belong_prov=na belong_local=na belong_ca=na community_rely=na volunteer=na community_org=na family_doctor=na healthcare_met=na life_satisfaction=na stress_free=na fueltype=1 faretype=1 | d=0.78 purp=shop season=na weather=na depart=midday city=london dow=7 start_hr=10 | car: t=3.13 c=0.14 a=1 ccharge=0 traffic_pct=0.11 walk: t=13.1 a=1 bike: t=5.53 a=1 pt: t=9.07 c=1.5 a=1 ivt=1 walk=8.07 xfer=0 ivt_rail=0 ivt_bus=1 xfer_count=0 -> {"choice": "car"}
\end{lstlisting}
\caption{Complete LPMC canonical training DSL.}
\end{figure}
\begin{figure}[!ht]
\begin{lstlisting}
age=4 gen=0 inc=4 nbcar=1 license=1 pass=0 hh_size=2 child=0 area_walk=3 area_pt=4 area_safe=2 bike_access=1 car_access=1 escooter=1 area_cycle=5 area_scooter=1 edu=3 employ=5 hh_fulltime=2 marital=1 dwelling_type=1 dwelling_tenure=1 born_ca=0 time_ca=3 status_ca=2 integ_econ=1 integ_social=1 integ_civic=9 integ_health=8 belong_prov=4 belong_local=1 belong_ca=5 community_rely=2 volunteer=1 community_org=2 family_doctor=4 healthcare_met=2 life_satisfaction=3 stress_free=4 first_class=na ticket_type=na who_pays=na luggage=na survey_group=na survey_mode=na sm_seats=na fueltype=na faretype=na | d=8.4 purp=work season=fall weather=sunny depart=am_peak city=toronto dow=na start_hr=na | car: t=24.6 c=9.2 a=1 park=4 bus: t=38.2 c=3.3 a=1 ivt=27.5 wait=0 walk=10.7 -> {"choice": "car"}
\end{lstlisting}
\caption{Complete BD canonical DSL (synthetic record).}
\end{figure}

Survey identity is used in the numerical utility settings, while the decoder processes the serialized record without an explicit survey embedding.

\begin{table}[tbp]
\centering\scriptsize
\caption{Core training settings of the proposed piecewise-linear and smooth formulations. Settings spanning both columns apply to both models.}
\label{tab:implementation}
\setlength{\tabcolsep}{4pt}
\begin{tabular}{lrr}
\toprule
Setting & Piecewise & Smooth\\
\midrule
Decoder layers / width / attention heads & \multicolumn{2}{r}{18 / 640 / 10}\\
Feed-forward width & \multicolumn{2}{r}{2,560}\\
Vocabulary size & \multicolumn{2}{r}{134}\\
Maximum full / context sequence lengths & \multicolumn{2}{r}{288 / 192}\\
Parameters & \multicolumn{2}{r}{89,128,152}\\
Batch size / dropout & \multicolumn{2}{r}{64 / 0.1}\\
Optimizer & \multicolumn{2}{r}{AdamW}\\
Initial / minimum learning rate & \multicolumn{2}{r}{$2\times10^{-4}$ / $10^{-5}$}\\
Warm-up updates & \multicolumn{2}{r}{500}\\
Cosine schedule horizon & \multicolumn{2}{r}{8 epochs}\\
Weight decay / gradient norm limit & \multicolumn{2}{r}{0.01 / 0.5}\\
EMA update rate & \multicolumn{2}{r}{0.001}\\
Source sampling temperature & \multicolumn{2}{r}{0.6}\\
Swissmetro / LPMC / BD loss weights & \multicolumn{2}{r}{2.0 / 2.0 / 0.3}\\
Next-token / LM-choice / KL weights & \multicolumn{2}{r}{0.05 / 1.0 / 0.05}\\
Utility choice weight & \multicolumn{2}{r}{1.0}\\
Knots of each function & \multicolumn{2}{r}{0 and training p20, p50, p80}\\
Slope between knots & constant & linear interpolation\\
Selected full-refit duration & 7 epochs & 5 epochs\\
\bottomrule
\end{tabular}
\end{table}

\subsection{Numerical initialization and optimization}\label{app:implementation-details}
Positive-value scales are calculated separately by survey and mode or component. When a mode has no positive observed costs, its scale uses the survey's pooled positive-cost 75th percentile, or one if no such values are available. Unsupported components use scale one, and all scales are bounded below by $10^{-4}$. Repeated quantile knots are separated by at least $10^{-4}$; components without observed support use knots $(0,0.2,0.5,1)$. The fixed multiplier for each time slot is $1/K_{di}^{\mathrm{time}}$, where $K_{di}^{\mathrm{time}}$ is the number of supported time components, bounded below by one. Count and congestion slots use a multiplier of 0.1. These initialization rules do not use an external VoT target.

Regularization averages over the relevant parameter arrays:
\begin{equation}
\begin{aligned}
 \mathcal R=10^{-3}\bigl[&
 \langle(C^f)^2\rangle+\langle(C^g)^2\rangle+
 \langle(b^f)^2\rangle+\langle(b^g)^2\rangle\\
 &{}+\langle(\Delta_r\log s)^2\rangle+
 \langle(\Delta_r\log g)^2\rangle+
 \langle m^2\rangle+\langle\delta^2\rangle\bigr].
\end{aligned}
 \label{eq:active-regularization}
\end{equation}
The penalties apply to context deviations, survey offsets, adjacent log-slope differences, missingness effects and explicit person-coefficient deviations. For numerical stability, LM logits are bounded to $[-30,30]$ and utility log-probabilities use a $10^{-7}$ probability floor.

Each training row in survey $d$ receives sampling weight $N_d^{-0.4}$, giving survey exposure proportional to $N_d^{0.6}$. An epoch comprises $\sum_dN_d$ draws with replacement. Estimation uses seed 42 and AdamW \citep{loshchilov2017decoupled} with batch size 64, initial learning rate $2\times10^{-4}$, weight decay 0.01 and gradient-norm limit 0.5. A 500-update warm-up precedes cosine decay towards $10^{-5}$ over eight epochs. Decoder computations use bfloat16 autocasting and utility computations use float32. Evaluation uses exponential moving-average parameters updated after each optimization step as $\bar\vartheta\leftarrow0.999\bar\vartheta+0.001\vartheta$.

Development selection minimizes $(2\,\mathrm{CEL}_{\mathrm{Swissmetro}}+2\,\mathrm{CEL}_{\mathrm{LPMC}}+0.3\,\mathrm{CEL}_{\mathrm{BD}})/4.3$ among admissible epochs. Admissibility requires numerical validity, correct response direction and at most 1\% near-flat observed-cost responses in each applicable mode, where near-flat is defined by $|\beta^c_{ni}|S_{di}<0.001$. Ties favour the earlier epoch. The selected durations are seven epochs for the piecewise-linear formulation and five for the smooth formulation. Final estimation uses the corresponding prefix of the same eight-epoch learning-rate schedule on all 72,686 training records. Tokenization, scales and knots are calculated from the training records available at each stage.

The decoder uses ten attention heads, feed-forward width 2,560, learned positional embeddings, GELU activations and dropout 0.1. These settings are common to both formulations. Records with invalid negative service attributes or an unavailable observed choice are rejected during input validation.

\section{Representation and utility parameterization}\label{app:representation-details}
The following specifications complete the representation and utility definitions used in Section~\ref{sec:method}.

Alternative blocks follow the canonical order car, bus, subway, train, walk, bike, SM and PT, retaining the modes represented in the record. Repeated field names are interpreted within their enclosing block. Survey and respondent identifiers are stored separately as provenance metadata, and legacy time- and cost-ratio fields are removed during canonicalization. The resulting representation uses a fixed ordering of named fields and alternatives.

The tokenizer contains 134 entries covering field keys, structural markers, modes, categorical values, digits and the decimal point. Field keys such as \texttt{t=} and \texttt{c=} are single tokens, while numeric values are encoded character by character unless they correspond to a recognized category. For example, \texttt{t=117} is encoded as \texttt{t=}, \texttt{1}, \texttt{1}, \texttt{7}. The choice prefix and mode answers have designated tokens. This bounded vocabulary is constructed for the survey domain and used to train the decoder from scratch.

Numerical utility inputs are parsed separately in their physical units. LPMC public transport retains rail, bus, access-walking and interchange time as distinct components, with their rounded sum checked against total time; transfer count is represented separately. Swissmetro expected waiting time is half the recorded headway, and costs incorporate the dataset's season-ticket correction. BD costs retain their CAD denomination. These survey mappings preserve the meaning of service attributes within the common record structure.

The decoder is initialized from scratch and comprises 18 layers with a hidden width of 640, giving approximately 89.1 million parameters for the complete model. The full and context sequences are limited to 288 and 192 tokens, respectively; records exceeding these limits are rejected. Although explicit survey embeddings are omitted, the decoder may infer survey membership from field coverage and value patterns. Survey identity also remains available to the numerical utility specification. Full architectural and training settings are reported in \ref{app:dsl}.

The context-dependent coefficients are specified as
\begin{equation}
\begin{aligned}
 \gamma_i(h_n)
 &=T_i\!\left(b_i+\delta_i(h_n)\right),\\
 \delta_i(h_n)&=0.25\tanh(W_i h_n+b_i^{\delta}).
\end{aligned}
 \label{eq:person-coefficients}
\end{equation}
Here, $T_i$ applies signed softplus transformations to designated coefficients, with raw arguments bounded to $[-20,20]$, and leaves the remaining coefficients unrestricted. These transformations constrain the explicit feature pathway; demographic changes can also affect the learned representation. Subtracting the car baseline identifies the common additive reference while retaining the generalized-cost contribution of every alternative, including car.

The component and outer functions have context-dependent slopes given by
\begin{align}
 s_{ndikr}
 &=\omega_{dik}\left[\operatorname{softplus}
       (a^f_{ikr}+b^f_{dik}+C^f_{ikr}(h_n))+\epsilon\right],
 \label{eq:component-slopes}\\
 g_{ndir}
 &=\operatorname{softplus}
       (a^g_{ir}+b^g_{di}+C^g_{ir}(h_n))+\epsilon,
 \qquad \epsilon=10^{-8}.
 \label{eq:outer-slopes}
\end{align}
The parameters $a^f$ and $a^g$ vary by mode and segment, and by component where applicable, while $b^f$ and $b^g$ introduce survey-specific offsets shared across segments. A two-layer network with hidden width 64 and GELU activation maps $h_n$ to the conditioning terms $C^f$ and $C^g$. Positivity guarantees increasing functions, while allowing successive slopes to increase or decrease accommodates both locally convex and locally concave responses.

Numerical scales and knots are determined from the relevant training partition and remain fixed during estimation. Scales use the 75th percentile of positive observed values for each survey, alternative and component, and component knots use zero and the 20th, 50th and 80th percentiles of the scaled values. The multipliers $\omega$ distribute initial weight across supported time components, with separate weights for count and congestion terms. Outer knots are obtained from the initial training generalized costs. The fallback rules for unsupported components and repeated quantiles are specified in \ref{app:implementation-details}.

The resulting functions are continuous and extend with the final slope beyond the last knot. Their derivatives are piecewise constant and may be discontinuous at internal knots. For numerical reporting, the implementation uses the left derivative at an internal knot and the right derivative at zero. This convention is retained when comparing analytical and numerical derivatives.

\section{BD input-precision diagnostic}\label{app:bdlm}\label{sec:bd-lm}
BD travel times differ in recording precision between chosen trajectories and routed non-chosen alternatives. Chosen car, walking and cycling times are serialized in whole minutes, compared with only 8--16\% of the corresponding non-chosen times. A classifier using decimal-place counts alone achieves 96.6\% test accuracy, indicating that recording precision contains information about the chosen alternative.

To assess the LM's sensitivity to this information, all alternative times are rounded to whole minutes and evaluated using the fixed fitted model. Cross-entropy increases from 0.2440 to 0.5639 and accuracy decreases from 91.14\% to 78.79\% (Table~\ref{tab:bdlm}). The loss increase is 0.320, with a respondent-cluster 95\% interval of $[0.166,0.510]$. Rounding changes the numerical values by at most half a minute as well as their precision, so the intervention is a sensitivity analysis rather than an isolated test of formatting. The original BD LM score is therefore not treated as evidence of a behavioural predictive advantage. The numerical utility pathway excludes textual precision directly, although shared training leaves open the possibility of an indirect representational effect. The single-survey BD LM loss of 0.1839, compared with 0.2440 for the joint LM, is subject to the same qualification.

\begin{table}[tbp]
\centering\scriptsize
\caption{BD holdout (2,900 records, 20 respondents): the LM head of the piecewise-linear formulation with the original inputs and with every alternative\textquotesingle s time rounded to whole minutes, beside the utility head, which does not read the serialized values. The rounded-minus-original CEL difference has a respondent-cluster 95\% interval of [0.166, 0.510].}
\label{tab:bdlm}
\begin{tabular}{lrr}
\toprule
Output and input & CEL & Accuracy (\%) \\
\midrule
LM head, original inputs & 0.2440 & 91.1 \\
LM head, times rounded to whole minutes & 0.5639 & 78.8 \\
Utility head (unaffected) & 0.4993 & 82.2 \\
\bottomrule
\end{tabular}
\end{table}

\section{Comparator selection protocol}\label{app:protocols}
The BD benchmark results retain the lower-cross-entropy fit from two available selection protocols, giving reported values of 0.376573 for RUMBoost-PCUF, 0.636806 for TasteNet and 0.593688 for ResLogit. The selection between protocols used test performance and therefore favours the benchmarks relative to a development-only procedure. The alternative development/refit protocol used respondent grouping with 16 development respondents. The comparison consequently concerns these reported fitted specifications rather than a uniformly selected ranking of model families.

PCUF optimization produced ordered knots and finite objective values, with some knot positions approaching their permitted bounds. Benchmark predictions were verified against the common test observations, although their behavioural magnitudes were not subjected to the full implementation checks used for the smooth formulation.

\section{Complete prediction and utility distributions}\label{app:distributions}
\begin{figure}[htbp]
\centering
\includegraphics[width=0.65\linewidth,keepaspectratio]{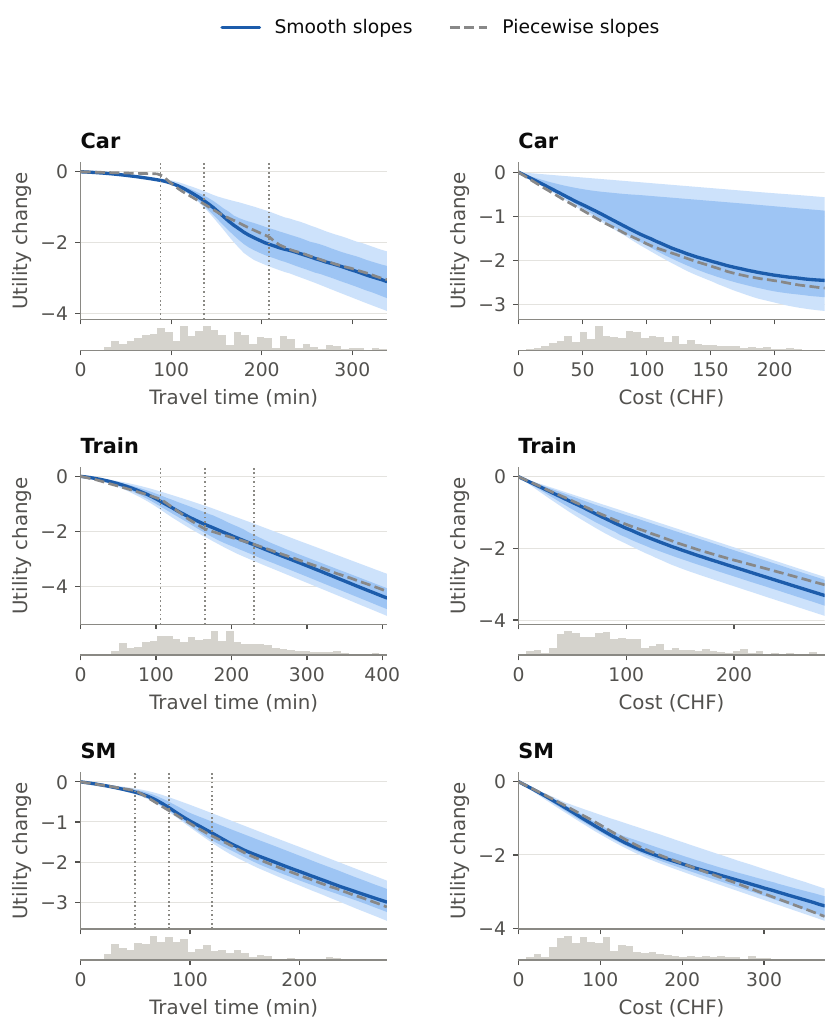}
\caption{Swissmetro. Utility responses for the smooth formulation, with median responses from the piecewise-linear formulation shown by dashed grey lines. Bands indicate the interquartile and 10th--90th percentile ranges; grey bars show attribute distributions. Conventions and sampling follow Figures~\ref{fig:utilities}--\ref{fig:utilities-last}; BD train uses all 145 eligible test records.}
\label{fig:utilities-all}
\end{figure}

\begin{figure}[htbp]
\centering
\includegraphics[width=0.65\linewidth,keepaspectratio]{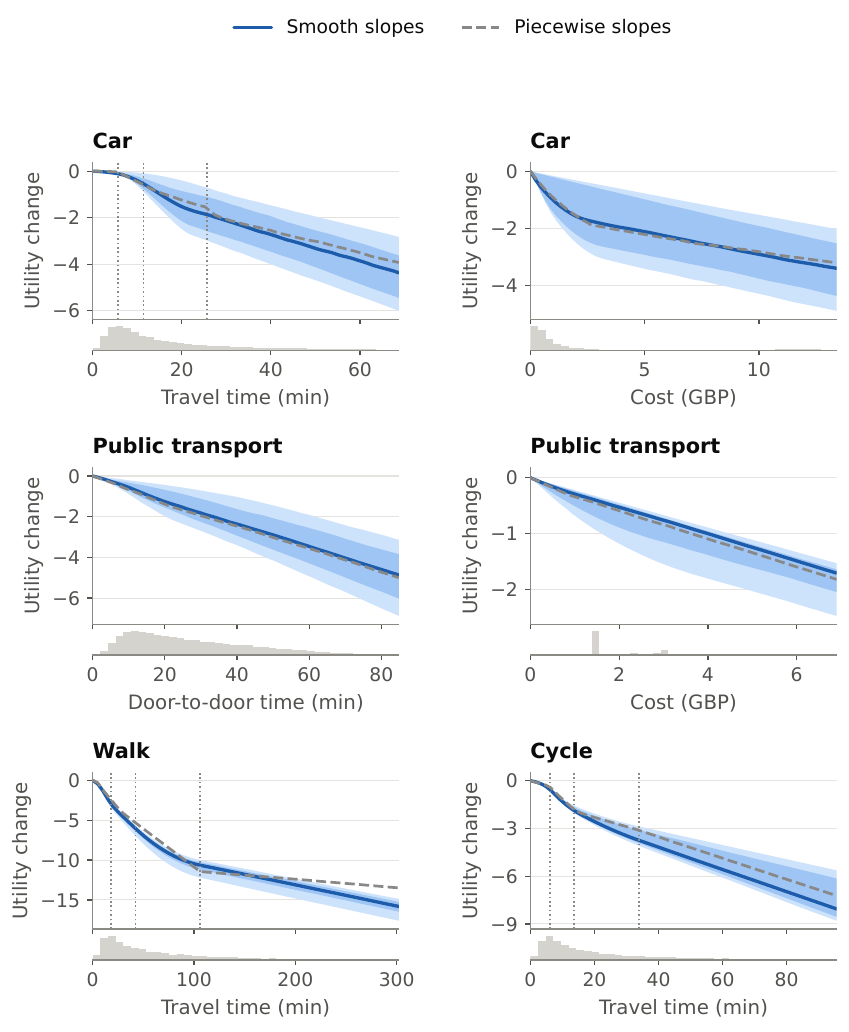}
\caption{LPMC. Utility responses for the smooth formulation, with median responses from the piecewise-linear formulation shown by dashed grey lines. Bands indicate the interquartile and 10th--90th percentile ranges; grey bars show attribute distributions. Conventions and sampling follow Figures~\ref{fig:utilities}--\ref{fig:utilities-last}; BD train uses all 145 eligible test records.}
\label{fig:utilities-all-2}
\end{figure}

\begin{figure}[htbp]
\centering
\includegraphics[width=0.65\linewidth,keepaspectratio]{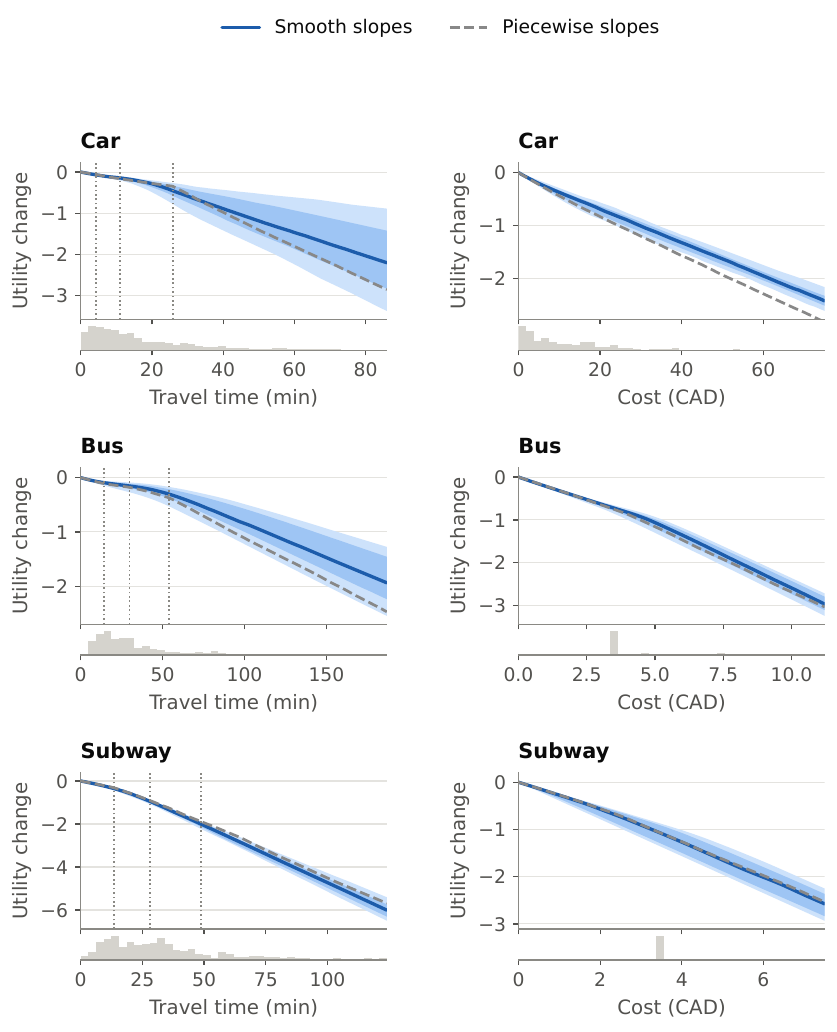}
\caption{BD, part 1. Utility responses for the smooth formulation, with median responses from the piecewise-linear formulation shown by dashed grey lines. Bands indicate the interquartile and 10th--90th percentile ranges; grey bars show attribute distributions. Conventions and sampling follow Figures~\ref{fig:utilities}--\ref{fig:utilities-last}; BD train uses all 145 eligible test records.}
\label{fig:utilities-all-3}
\end{figure}

\begin{figure}[htbp]
\centering
\includegraphics[width=0.65\linewidth,keepaspectratio]{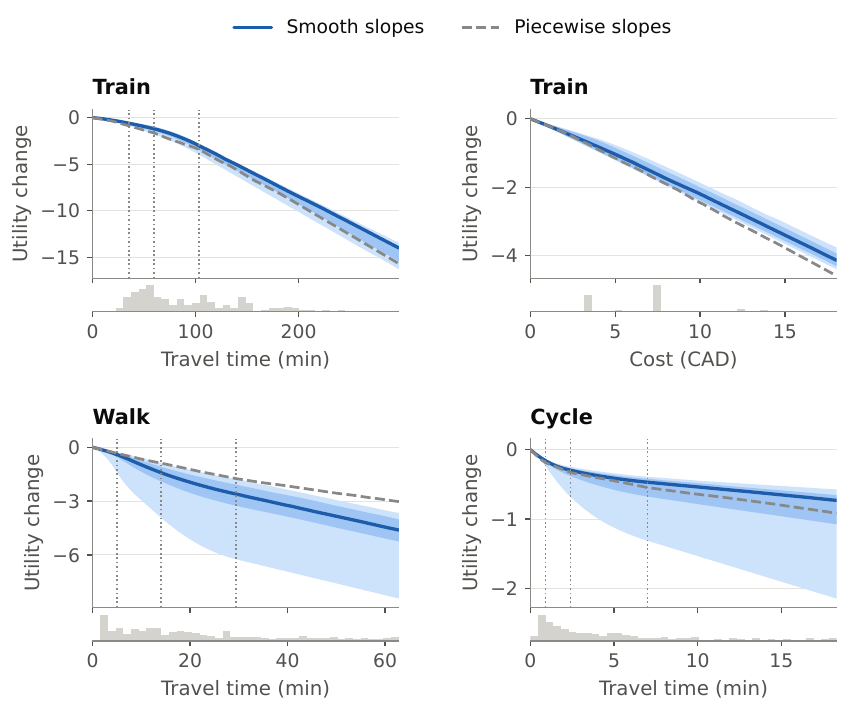}
\caption{BD, part 2. Utility responses for the smooth formulation, with median responses from the piecewise-linear formulation shown by dashed grey lines. Bands indicate the interquartile and 10th--90th percentile ranges; grey bars show attribute distributions. Conventions and sampling follow Figures~\ref{fig:utilities}--\ref{fig:utilities-last}; BD train uses all 145 eligible test records.}
\label{fig:utilities-all-4}\label{fig:utilities-all-last}
\end{figure}

\begin{table}[tbp]
\centering\scriptsize
\caption{Observed and mean predicted mode shares on the holdouts (percentages; probability averages, not argmax shares): utility and LM heads of the piecewise-linear formulation and utility head of the smooth formulation.}
\label{tab:shares}
\begin{tabular}{llrrrr}
\toprule
Dataset & Mode & Observed & Utility head & LM head & Smooth version \\
\midrule
Swissmetro & Car & 34.14 & 31.85 & 31.04 & 32.71 \\
Swissmetro & Train & 8.13 & 10.36 & 10.91 & 10.20 \\
Swissmetro & SM & 57.73 & 57.79 & 58.05 & 57.09 \\
\addlinespace
LPMC & Car & 42.83 & 44.39 & 44.11 & 44.18 \\
LPMC & Walk & 17.80 & 16.70 & 16.84 & 16.85 \\
LPMC & Cycle & 3.27 & 2.75 & 2.76 & 2.61 \\
LPMC & PT & 36.10 & 36.16 & 36.29 & 36.35 \\
\addlinespace
BD & Car & 35.76 & 37.15 & 33.45 & 35.40 \\
BD & Bus & 8.83 & 8.53 & 11.49 & 9.31 \\
BD & Subway & 9.41 & 9.63 & 10.02 & 9.82 \\
BD & Train & 1.59 & 1.48 & 1.71 & 1.41 \\
BD & Walk & 42.07 & 42.24 & 41.92 & 42.65 \\
BD & Cycle & 2.34 & 0.97 & 1.41 & 1.41 \\
\bottomrule
\end{tabular}
\end{table}
This appendix reports the mode-share predictions and complete behavioural distributions for eligible test observations. Figures~\ref{fig:utilities-all}--\ref{fig:utilities-all-last} extends the utility-function plots to all modes. The quantile tables use uncapped values and distinguish the populations relevant to each measure. Cost-derivative summaries include observed zero costs, whereas VoT requires both positive observed cost and positive component time. Components for which a monetary ratio is inapplicable are identified in the eligibility table.

The distinction between observed and positive values affects the derivative summaries. For example, the LPMC rail-time component includes 26,320 observed entries, with median derivative approximately $-0.00251$ when zeros are retained. Among the 8,574 entries with positive rail time, the median is approximately $-0.00525$. These summaries describe different populations; the eligibility rules are identical for the piecewise and smooth formulations.

\begingroup\scriptsize
\setlength{\tabcolsep}{3pt}
\begin{longtable}{llrrrrrr}
\caption{Smooth formulation: full observed-component utility marginal-derivative distributions on the holdouts, including observed zero times. Cost is per survey currency unit; time components are per minute, counts per transfer and congestion per recorded proportion. LPMC PT t is rail time and ivt is bus time.}\label{tab:allbetas}\\
\toprule
Survey/mode & Attribute & N & Min & p05 & Median & p95 & Max \\
\midrule\endfirsthead
\toprule
Survey/mode & Attribute & N & Min & p05 & Median & p95 & Max \\
\midrule\endhead
\bottomrule\endfoot
Swissmetro/car & cost & 2,718 & -0.02017 & -0.01842 & -0.0134 & -0.002096 & -0.001403 \\
Swissmetro/car & t & 2,718 & -0.03462 & -0.02475 & -0.009821 & -0.002728 & -0.001037 \\
Swissmetro/train & cost & 2,718 & -0.02536 & -0.02196 & -0.009995 & -0.009319 & -0.008869 \\
Swissmetro/train & t & 2,718 & -0.02565 & -0.0206 & -0.01074 & -0.006606 & -0.004477 \\
Swissmetro/train & wait & 2,718 & -0.03572 & -0.02614 & -0.01322 & -0.008771 & -0.008262 \\
Swissmetro/SM & cost & 2,718 & -0.01715 & -0.01575 & -0.009955 & -0.007542 & -0.004868 \\
Swissmetro/SM & t & 2,718 & -0.02596 & -0.021 & -0.01118 & -0.004253 & -0.002048 \\
Swissmetro/SM & wait & 2,718 & -0.0409 & -0.03545 & -0.01896 & -0.01064 & -0.008437 \\
LPMC/car & cost & 26,320 & -1.993 & -1.758 & -0.9076 & -0.1354 & -0.1013 \\
LPMC/car & t & 26,320 & -0.1822 & -0.1424 & -0.06691 & -0.01911 & -0.0009972 \\
LPMC/car & traffic\_pct & 26,320 & -3.495 & -2.387 & -1.064 & -0.1947 & -0.09928 \\
LPMC/walk & t & 26,320 & -0.2992 & -0.2438 & -0.1122 & -0.02495 & -0.02337 \\
LPMC/bike & t & 26,320 & -0.2772 & -0.21 & -0.1027 & -0.04805 & -0.0322 \\
LPMC/pt & cost & 26,320 & -0.8574 & -0.6791 & -0.249 & -0.2165 & -0.204 \\
LPMC/pt & t & 26,320 & -0.08913 & -0.03685 & -0.002512 & -0.001259 & -0.000946 \\
LPMC/pt & ivt & 26,320 & -0.1405 & -0.07317 & -0.03757 & -0.01767 & -0.007889 \\
LPMC/pt & walk & 26,320 & -0.233 & -0.1639 & -0.08633 & -0.04375 & -0.01109 \\
LPMC/pt & xfer & 26,320 & -0.1681 & -0.1215 & -0.05489 & -0.03645 & -0.03266 \\
LPMC/pt & xfer\_count & 26,320 & -0.6619 & -0.4792 & -0.1663 & -0.1111 & -0.06834 \\
BD/car & cost & 1,506 & -0.1078 & -0.05248 & -0.03542 & -0.02504 & -0.01278 \\
BD/car & t & 1,506 & -0.1174 & -0.04364 & -0.0183 & -0.007196 & -0.004656 \\
BD/bus & cost & 1,487 & -0.321 & -0.3145 & -0.1959 & -0.1627 & -0.1479 \\
BD/bus & t & 1,487 & -0.01854 & -0.0143 & -0.004879 & -0.0018 & -0.001195 \\
BD/subway & cost & 708 & -0.4153 & -0.4048 & -0.3677 & -0.2548 & -0.2344 \\
BD/subway & t & 708 & -0.06562 & -0.05812 & -0.04729 & -0.02335 & -0.01701 \\
BD/train & cost & 145 & -0.2624 & -0.248 & -0.2331 & -0.1505 & -0.1465 \\
BD/train & t & 145 & -0.06669 & -0.06364 & -0.03875 & -0.01643 & -0.01452 \\
BD/walk & t & 2,235 & -0.5383 & -0.2456 & -0.06582 & -0.04789 & -0.03764 \\
BD/bike & t & 1,283 & -0.3716 & -0.2538 & -0.05574 & -0.0205 & -0.009298 \\
\end{longtable}
\endgroup
\begingroup\scriptsize
\setlength{\tabcolsep}{3pt}
\begin{longtable}{llrrrrrr}
\caption{Smooth formulation: own-probability elasticity distributions over all eligible held-out records. Time denotes a proportional change in observed minute components. Cost requires positive observed cost.}\label{tab:allelasticities}\\
\toprule
Survey/mode & Attribute & N & Min & p05 & Median & p95 & Max \\
\midrule\endfirsthead
\toprule
Survey/mode & Attribute & N & Min & p05 & Median & p95 & Max \\
\midrule\endhead
\bottomrule\endfoot
Swissmetro/car & cost & 2,718 & -1.595 & -1.197 & -0.3963 & -0.1088 & -0.0002308 \\
Swissmetro/car & time & 2,718 & -4.547 & -2.84 & -0.9809 & -0.08714 & -0.0006405 \\
Swissmetro/train & cost & 2,421 & -4.269 & -2.143 & -1.013 & -0.3476 & -0.0246 \\
Swissmetro/train & time & 2,718 & -11.41 & -3.958 & -2.384 & -0.5094 & -0.03387 \\
Swissmetro/SM & cost & 2,421 & -2.631 & -1.227 & -0.407 & -0.0989 & -0.01673 \\
Swissmetro/SM & time & 2,718 & -8.954 & -1.807 & -0.4531 & -0.07035 & -0.01716 \\
LPMC/car & cost & 26,320 & -3.127 & -1.725 & -0.1648 & -0.03105 & -0.0009488 \\
LPMC/car & time & 26,320 & -8.538 & -2.392 & -0.3052 & -0.02556 & -0.001035 \\
LPMC/walk & time & 26,320 & -15.12 & -5.961 & -3.695 & -0.4335 & -0.005645 \\
LPMC/bike & time & 26,320 & -12.95 & -4.412 & -1.692 & -0.2992 & -0.01704 \\
LPMC/pt & cost & 18,120 & -3.299 & -0.8628 & -0.3556 & -0.02631 & -0.0009154 \\
LPMC/pt & time & 26,320 & -8.021 & -2.424 & -0.8537 & -0.07738 & -0.001087 \\
BD/car & cost & 1,476 & -1.887 & -0.4149 & -0.02828 & -0.001918 & -4.008e-07 \\
BD/car & time & 1,506 & -6.972 & -0.4945 & -0.02937 & -0.001931 & -4.609e-07 \\
BD/bus & cost & 1,487 & -7.992 & -2.349 & -0.593 & -0.1213 & -0.0021 \\
BD/bus & time & 1,487 & -4.785 & -1.52 & -0.06525 & -0.01661 & -0.0008406 \\
BD/subway & cost & 708 & -2.947 & -1.388 & -0.8763 & -0.04257 & -0.006107 \\
BD/subway & time & 708 & -9.219 & -4.884 & -0.9324 & -0.01251 & -0.0007671 \\
BD/train & cost & 145 & -5.071 & -3.2 & -1.522 & -0.08449 & -0.05786 \\
BD/train & time & 145 & -29.73 & -10.85 & -2.159 & -0.08417 & -0.05262 \\
BD/walk & time & 2,235 & -4.636 & -3.156 & -0.5127 & -0.0009658 & -0.0002539 \\
BD/bike & time & 1,283 & -3.027 & -0.6892 & -0.1564 & -0.07382 & -0.05115 \\
\end{longtable}
\endgroup
\begingroup\scriptsize
\setlength{\tabcolsep}{3pt}
\begin{longtable}{llrrrrrr}
\caption{Smooth formulation: uncapped component-specific VoT distributions over all eligible held-out records. Units are CHF/hour for Swissmetro, GBP/hour for LPMC and CAD/hour for BD. For LPMC PT, t denotes rail and ivt denotes bus.}\label{tab:allvot}\\
\toprule
Survey/mode & Component & N & Min & p05 & Median & p95 & Max \\
\midrule\endfirsthead
\toprule
Survey/mode & Component & N & Min & p05 & Median & p95 & Max \\
\midrule\endhead
\bottomrule\endfoot
Swissmetro/car & t & 2,718 & 6.982 & 12.08 & 81.13 & 259.6 & 276.5 \\
Swissmetro/train & t & 2,421 & 28.02 & 35.72 & 59.08 & 68.67 & 74.24 \\
Swissmetro/train & wait & 2,421 & 52.62 & 52.98 & 57.59 & 84.73 & 86.36 \\
Swissmetro/SM & t & 2,421 & 23.01 & 27.27 & 80.97 & 89.71 & 93.46 \\
Swissmetro/SM & wait & 2,421 & 68.67 & 76 & 92.86 & 158.2 & 161.6 \\
LPMC/car & t & 26,320 & 0.2667 & 0.8228 & 7.209 & 22.92 & 24.98 \\
LPMC/pt & t & 7,138 & 0.2477 & 0.3122 & 0.969 & 10.3 & 11.03 \\
LPMC/pt & ivt & 14,127 & 2.224 & 3.2 & 7.401 & 11.02 & 11.8 \\
LPMC/pt & walk & 18,073 & 3.125 & 8.353 & 16.74 & 22.37 & 25.92 \\
LPMC/pt & xfer & 6,493 & 9.296 & 9.727 & 12.09 & 15.7 & 16.72 \\
BD/car & t & 1,476 & 9.472 & 13.21 & 25.59 & 98.55 & 230.5 \\
BD/bus & t & 1,487 & 0.4656 & 0.6569 & 1.508 & 2.772 & 3.7 \\
BD/subway & t & 708 & 4.354 & 5.489 & 7.812 & 8.741 & 9.546 \\
BD/train & t & 145 & 5.89 & 6.24 & 10.29 & 16.52 & 19.11 \\
\end{longtable}
\endgroup
\begingroup\scriptsize
\setlength{\tabcolsep}{3pt}
\begin{longtable}{llrrrr}
\caption{VoT eligibility (identical for both models). Population requires positive observed component time. Cost exclusions comprise missing or nonpositive cost; weak exclusions cover insufficient or nonfinite cost derivatives.}\label{tab:voteligibility}\\
\toprule
Survey/mode & Component & Population & Eligible & Cost excl. & Weak excl. \\
\midrule\endfirsthead
\toprule
Survey/mode & Component & Population & Eligible & Cost excl. & Weak excl. \\
\midrule\endhead
\bottomrule\endfoot
Swissmetro/car & t & 2,718 & 2,718 & 0 & 0 \\
Swissmetro/train & t & 2,718 & 2,421 & 297 & 0 \\
Swissmetro/train & wait & 2,718 & 2,421 & 297 & 0 \\
Swissmetro/SM & t & 2,718 & 2,421 & 297 & 0 \\
Swissmetro/SM & wait & 2,718 & 2,421 & 297 & 0 \\
LPMC/car & t & 26,320 & 26,320 & 0 & 0 \\
LPMC/walk & t & 26,320 & 0 & 26,320 & 0 \\
LPMC/bike & t & 26,320 & 0 & 26,320 & 0 \\
LPMC/pt & t & 8,574 & 7,138 & 1,436 & 0 \\
LPMC/pt & ivt & 21,513 & 14,127 & 7,386 & 0 \\
LPMC/pt & walk & 26,250 & 18,073 & 8,177 & 0 \\
LPMC/pt & xfer & 8,254 & 6,493 & 1,761 & 0 \\
BD/car & t & 1,506 & 1,476 & 30 & 0 \\
BD/bus & t & 1,487 & 1,487 & 0 & 0 \\
BD/subway & t & 708 & 708 & 0 & 0 \\
BD/train & t & 145 & 145 & 0 & 0 \\
BD/walk & t & 2,235 & 0 & 2,235 & 0 \\
BD/bike & t & 1,283 & 0 & 1,283 & 0 \\
\end{longtable}
\endgroup

\begin{figure}[htbp]
\centering
\includegraphics[width=0.65\linewidth,keepaspectratio]{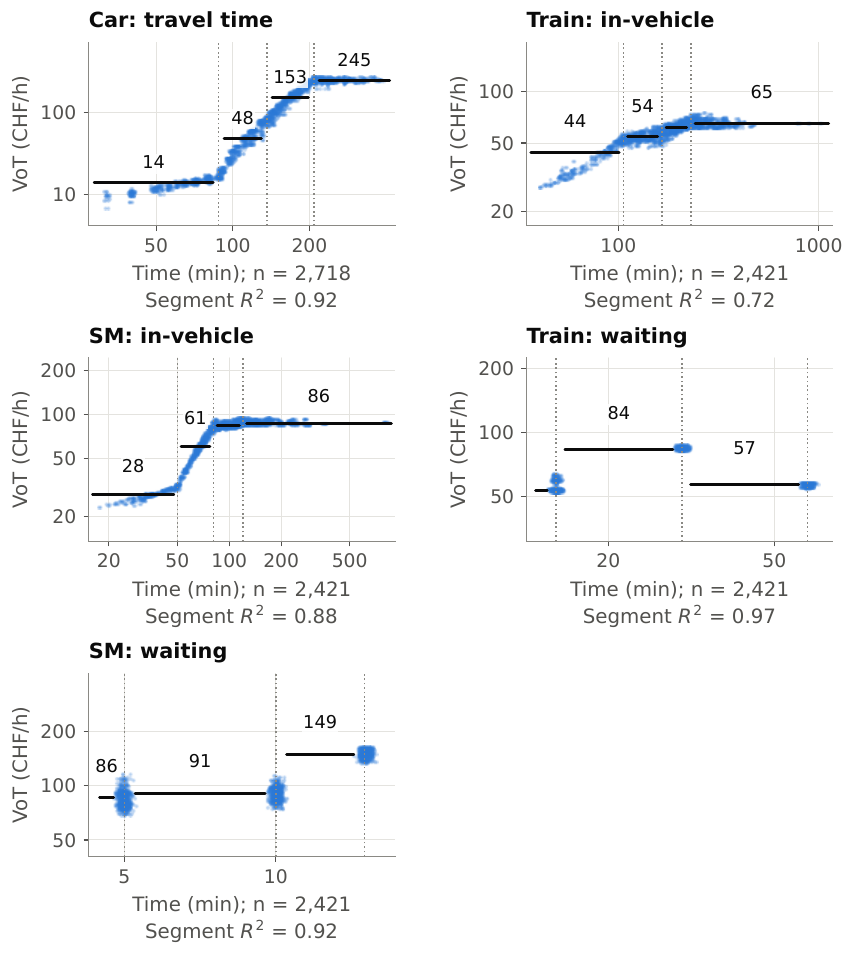}
\caption{Swissmetro. Component-specific values of time for the smooth formulation. Points represent all eligible test observations without display caps, and dashed lines mark time knots. Black bars and labels report median VoT within each knot segment; segment $R^2$ measures the share of variance in $\log_{10}$ VoT explained by segment membership. Swissmetro waiting time is half the headway. Counts refer to records, not independent travellers.}
\label{fig:vot}
\end{figure}

\begin{figure}[htbp]
\centering
\includegraphics[width=0.65\linewidth,keepaspectratio]{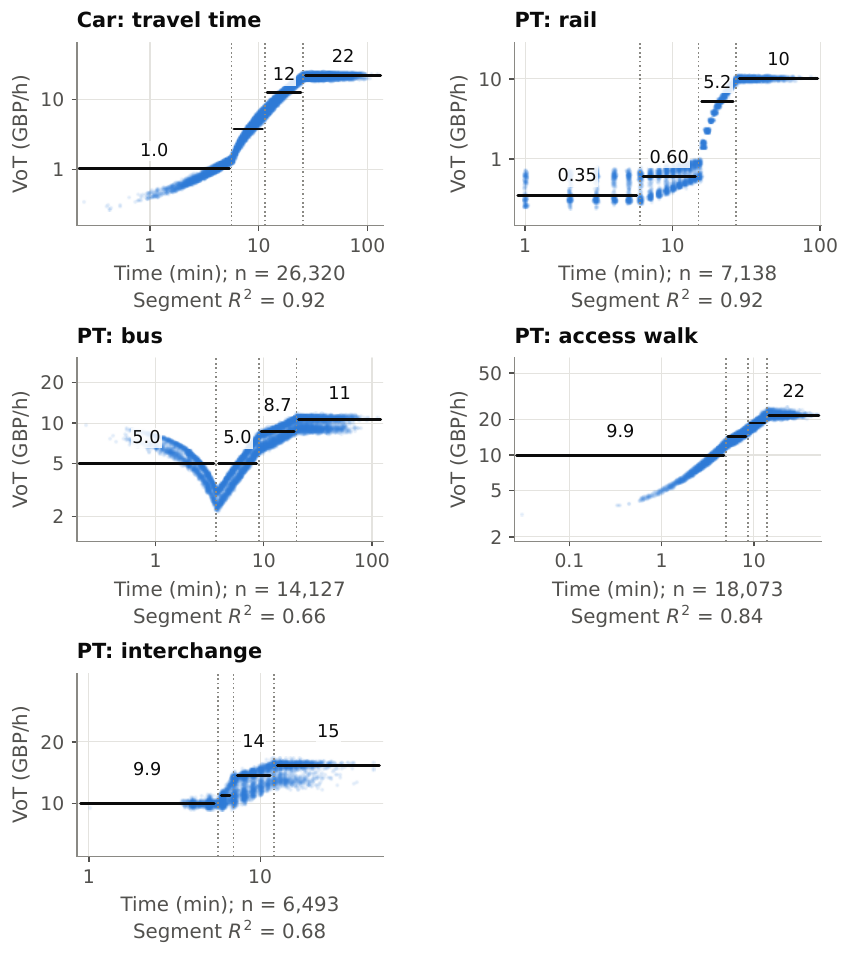}
\caption{LPMC. Component-specific values of time for the smooth formulation. Points represent all eligible test observations without display caps, and dashed lines mark time knots. Black bars and labels report median VoT within each knot segment; segment $R^2$ measures the share of variance in $\log_{10}$ VoT explained by segment membership. Swissmetro waiting time is half the headway. Counts refer to records, not independent travellers.}
\label{fig:vot-2}
\end{figure}

\begin{figure}[htbp]
\centering
\includegraphics[width=0.65\linewidth,keepaspectratio]{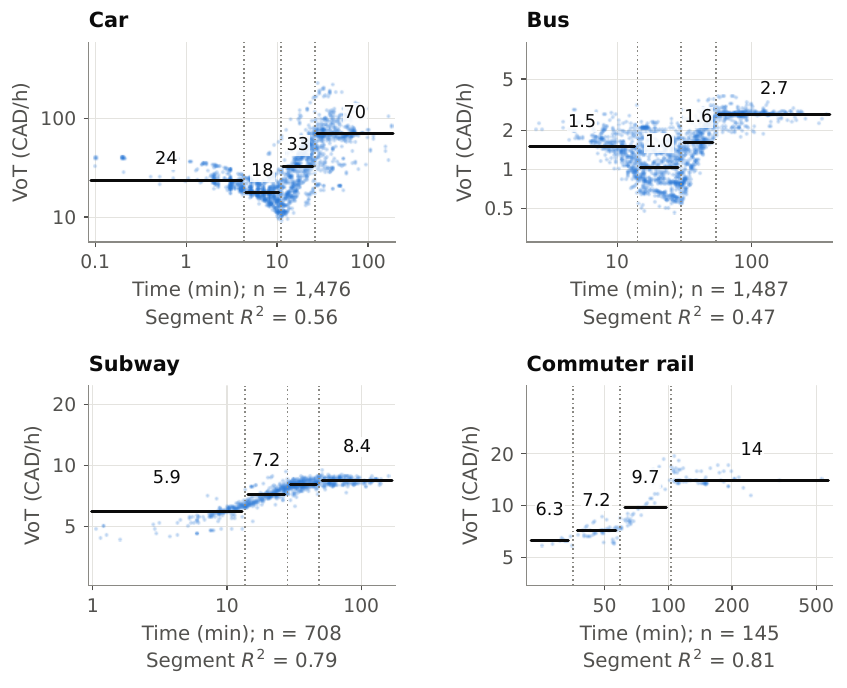}
\caption{BD. Component-specific values of time for the smooth formulation. Points represent all eligible test observations without display caps, and dashed lines mark time knots. Black bars and labels report median VoT within each knot segment; segment $R^2$ measures the share of variance in $\log_{10}$ VoT explained by segment membership. Swissmetro waiting time is half the headway. Counts refer to records, not independent travellers.}
\label{fig:vot-3}\label{fig:vot-last}
\end{figure}

\clearpage

\bibliographystyle{elsarticle-harv}
\bibliography{main}
\end{document}